\documentclass[10pt,twocolumn,letterpaper]{article}

\usepackage[pagenumbers]{cvpr}

\usepackage{multirow}
\usepackage{array}
\usepackage{bm}
\usepackage{tikz}
\usetikzlibrary{positioning,arrows.meta,calc,fit,backgrounds,shapes.geometric,shapes.misc,decorations.pathreplacing,decorations.text,shadows.blur}
\usepackage{pgfplots}
\pgfplotsset{compat=1.18}
\usepgfplotslibrary{groupplots}
\usepackage{algorithm}
\usepackage{algpseudocode}
\usepackage[most]{tcolorbox}
\usepackage{placeins}

\graphicspath{{figures/}}

\definecolor{cEoH}{HTML}{0072B2}
\definecolor{cFun}{HTML}{009E73}
\definecolor{cOAE}{HTML}{CC79A7}
\definecolor{cOurs}{HTML}{D62728}
\definecolor{cInk}{HTML}{343A40}
\definecolor{cGray}{HTML}{868E96}
\usepackage{colortbl}
\definecolor{cOursRow}{HTML}{F7E2EC}
\newcommand{\oursrow}{\rowcolor{cOursRow}}
\newcommand{\shadedbottomrule}{\noalign{{\color{cOursRow}\hrule height \aboverulesep}}\specialrule{\heavyrulewidth}{0pt}{\belowbottomsep}}
\definecolor{cModel}{HTML}{D55E00}\definecolor{cModelF}{HTML}{FDEEE3}
\definecolor{cProc}{HTML}{1F5FAD}\definecolor{cProcF}{HTML}{E8F0FA}
\definecolor{cSee}{HTML}{6A3FB5}\definecolor{cSeeF}{HTML}{F1ECFA}
\definecolor{cScreen}{HTML}{0F7F75}
\definecolor{cEval}{HTML}{2F7D3A}\definecolor{cEvalF}{HTML}{E9F5EA}
\definecolor{cPrior}{HTML}{8A9099}\definecolor{cPriorF}{HTML}{F1F2F4}
\definecolor{cGold}{HTML}{E0A21B}

\newcommand{\icEye}[3]{%
  \begin{scope}[shift={#1}, scale=#3]
    \fill[white] (-0.5,0) .. controls (-0.2,0.33) and (0.2,0.33) .. (0.5,0) .. controls (0.2,-0.33) and (-0.2,-0.33) .. (-0.5,0) -- cycle;
    \fill[#2!80] (0,0) circle (0.19);
    \fill[#2!30!black] (0,0) circle (0.085);
    \fill[white] (0.06,0.07) circle (0.04);
    \draw[#2!60!black, line width=1.1pt] (-0.5,0) .. controls (-0.2,0.33) and (0.2,0.33) .. (0.5,0) .. controls (0.2,-0.33) and (-0.2,-0.33) .. (-0.5,0) -- cycle;
  \end{scope}}
\newcommand{\icEyeClosed}[3]{%
  \begin{scope}[shift={#1}, scale=#3]
    \draw[#2, line width=1.1pt] (-0.5,0.06) .. controls (-0.2,-0.24) and (0.2,-0.24) .. (0.5,0.06);
    \foreach \x/\y/\a in {-0.32/-0.07/-115, -0.11/-0.15/-97, 0.11/-0.15/-83, 0.32/-0.07/-65}
      \draw[#2, line width=0.9pt] (\x,\y) -- ++(\a:0.13);
  \end{scope}}
\newcommand{\icDie}[3]{%
  \begin{scope}[shift={#1}, scale=#3, rotate=14]
    \draw[#2, line width=0.9pt, fill=white, rounded corners=2pt] (-0.17,-0.17) rectangle (0.17,0.17);
    \foreach \p in {(-0.08,0.08),(0,0),(0.08,-0.08)} \fill[#2] \p circle (0.032);
  \end{scope}}
\newcommand{\icPencil}[4]{%
  \begin{scope}[shift={#1}, scale=#3, rotate=#4]
    \fill[#2] (-0.05,-0.08) rectangle (0.05,0.24);
    \fill[#2!35] (-0.05,0.24) rectangle (0.05,0.3);
    \fill[#2!20] (-0.05,-0.08) -- (0.05,-0.08) -- (0,-0.2) -- cycle;
    \fill[#2!80!black] (-0.017,-0.16) -- (0.017,-0.16) -- (0,-0.2) -- cycle;
  \end{scope}}
\newcommand{\icCompass}[4]{%
  \begin{scope}[shift={#1}, scale=#3]
    \draw[#2, line width=0.9pt, fill=white] (0,0) circle (0.27);
    \foreach \a in {0,90,180,270} \draw[#2!60, line width=0.7pt] (\a:0.265) -- (\a:0.2);
    \foreach \a in {45,135,225,315} \fill[#2!45] (\a:0.215) circle (0.012);
    \fill[#2, rotate=#4] (0,0.205) -- (0.07,0) -- (-0.07,0) -- cycle;
    \fill[#2!30, rotate=#4] (0,-0.205) -- (0.07,0) -- (-0.07,0) -- cycle;
    \fill[white] (0,0) circle (0.026);
  \end{scope}}
\newcommand{\icNet}[4]{%
  \begin{scope}[shift={#1}, scale=#3]
    \draw[#2, line width=0.8pt, fill=white, rounded corners=3pt] (-0.36,-0.27) rectangle (0.36,0.27);
    \ifcase#4
      \coordinate (a1) at (-0.22,0.08); \coordinate (a2) at (-0.22,-0.08);
      \coordinate (b1) at (0,0.12); \coordinate (b2) at (0,0); \coordinate (b3) at (0,-0.12);
      \coordinate (c1) at (0.22,0.06); \coordinate (c2) at (0.22,-0.06);
      \foreach \u in {a1,a2} \foreach \v in {b1,b2,b3} \draw[#2!45, line width=0.45pt] (\u) -- (\v);
      \foreach \u in {b1,b2,b3} \foreach \v in {c1,c2} \draw[#2!45, line width=0.45pt] (\u) -- (\v);
      \foreach \n in {a1,a2,b1,b2,b3,c1,c2} \fill[#2] (\n) circle (0.045);
    \or
      \coordinate (a1) at (-0.22,0.08); \coordinate (a2) at (-0.22,-0.08);
      \coordinate (b1) at (0,0.17); \coordinate (b2) at (0,0.06); \coordinate (b3) at (0,-0.06); \coordinate (b4) at (0,-0.17);
      \coordinate (c1) at (0.22,0.06); \coordinate (c2) at (0.22,-0.06);
      \foreach \u in {a1,a2} \foreach \v in {b1,b2,b3,b4} \draw[#2!45, line width=0.45pt] (\u) -- (\v);
      \foreach \u in {b1,b2,b3,b4} \foreach \v in {c1,c2} \draw[#2!45, line width=0.45pt] (\u) -- (\v);
      \foreach \n in {a1,a2,b1,b2,b3,b4,c1,c2} \fill[#2] (\n) circle (0.045);
    \or
      \coordinate (a1) at (-0.24,0.0); \coordinate (b1) at (-0.08,0.1); \coordinate (b2) at (-0.08,-0.1);
      \coordinate (d1) at (0.08,0.1); \coordinate (d2) at (0.08,-0.1); \coordinate (c1) at (0.24,0.0);
      \foreach \u/\v in {a1/b1,a1/b2,b1/d1,b1/d2,b2/d1,b2/d2,d1/c1,d2/c1} \draw[#2!45, line width=0.45pt] (\u) -- (\v);
      \draw[#2!60, line width=0.5pt] (a1) .. controls (-0.1,-0.24) and (0.1,-0.24) .. (c1);
      \foreach \n in {a1,b1,b2,d1,d2,c1} \fill[#2] (\n) circle (0.045);
    \fi
  \end{scope}}
\newcommand{\icChip}[3]{%
  \begin{scope}[shift={#1}, scale=#3]
    \foreach \t in {-0.08,0,0.08} \draw[#2, line width=0.8pt] (\t,0.15) -- (\t,0.23) (\t,-0.15) -- (\t,-0.23) (0.15,\t) -- (0.23,\t) (-0.15,\t) -- (-0.23,\t);
    \draw[#2, line width=0.9pt, fill=white, rounded corners=1.5pt] (-0.15,-0.15) rectangle (0.15,0.15);
    \fill[#2!45] (-0.07,-0.07) rectangle (0.07,0.07);
  \end{scope}}

\newcommand{\method}{SpikeRSI\xspace}
\newcommand{\casestep}[1]{\tikz[baseline=(n.base)]{\node[circle, fill=cOurs!75!black, text=white, inner sep=0.5pt, font=\tiny\bfseries] (n) {#1};}}

\tcbuselibrary{listings,breakable,skins}
\definecolor{cardbg}{HTML}{F6F8FB}
\newtcolorbox{textcard}[2]{%
  enhanced, breakable, title={\hspace*{7.4mm}#1}, label={#2},
  colback=white, colframe=cProc!38, boxrule=0.55pt, arc=2.2mm,
  colbacktitle=cProcF, coltitle=cProc!85!black, fonttitle=\sffamily\bfseries\scriptsize,
  titlerule=0.4pt, titlerule style={cProc!30}, toptitle=0.9mm, bottomtitle=0.9mm,
  left=2.2mm, right=2.2mm, top=1.4mm, bottom=1.6mm, fontupper=\sffamily\scriptsize,
  overlay unbroken and first={%
    \foreach \c [count=\i] in {red!50!white, orange!65!white, green!40!gray}
      \fill[\c] ([xshift=2.4mm+\i*2.3mm-2.3mm, yshift=-2.35mm]frame.north west) circle (0.72mm);},
}
\newcommand{\code}[1]{\textcolor{cProc!80!black}{\ttfamily #1}}
\newcommand{\cardheading}[1]{\par\medskip{\color{cProc!85!black}\bfseries\footnotesize #1}\par\smallskip}
\newlist{cardenum}{enumerate}{2}
\setlist[cardenum]{label=\arabic*., leftmargin=1.5em, itemsep=1.5pt, topsep=1.5pt, parsep=0pt}
\newlist{carditem}{itemize}{2}
\setlist[carditem]{label={\color{cProc}\tiny$\bullet$}, leftmargin=1.2em, itemsep=1pt, topsep=1pt, parsep=0pt}
\lstnewenvironment{cardcode}{\lstset{basicstyle=\ttfamily\tiny, breaklines=true, columns=fullflexible,
  keepspaces=true, frame=none, backgroundcolor=\color{cardbg}, xleftmargin=2pt, aboveskip=2pt, belowskip=2pt}}{}

\definecolor{cvprblue}{rgb}{0.21,0.49,0.74}
\usepackage[pagebackref,breaklinks,colorlinks,allcolors=cvprblue]{hyperref}

\title{\method: Recursive Self-Improvement for Spiking Neural Network Design}

\author{Wangcheng Tao\qquad Zhanglu Yan\thanks{Corresponding author.}\qquad Kaiwen Tang\qquad Weng-Fai Wong\\
National University of Singapore
}

\begin{document}
\maketitle
\begin{abstract}
In recursive self-improvement (RSI), AI systems design better AI systems and improve how they design them.
Spiking neural networks (SNNs) are ideal targets for RSI, because they respond quickly, serve diverse scenarios, offer a large design space, and train at low cost.
Architecture, neuron dynamics, and temporal processing jointly define a spiking model, which is judged by both accuracy and synaptic operations (SynOps).
Current neural architecture search for SNNs explores a predefined space, and program search with large language models (LLMs) uses an LLM as a variation operator inside a fixed evolutionary procedure.
We present \method, which brings RSI to SNN design.
An agent improves complete spiking models together with the procedure that produces them.
In a sighted search, the agent derives each change from spike-level reasoning about the trained models, for instance about the input spike rate and SynOps of each layer.
The procedure includes screening runs, design rules, and plans, and later iterations inherit and refine it.
Resource-aware objectives weigh accuracy against SynOps.
A soft constraint trades one against the other, and a hard constraint caps SynOps.
With the same initial model, LLM, and budget of 100 trained candidates, \method outperforms EoH, FunSearch, and OpenArchEvo on four datasets under both constraints.
Under the hard constraint, it improves the accuracy of the initial model by 6.5 to 19.7 points.
Under the soft constraint, its selected models need 6\% to 13\% of the SynOps of the initial model.
On CIFAR10-DVS, \method also improves larger initial models with residual and transformer architectures.
\end{abstract}

\section{Introduction}
\label{sec:intro}

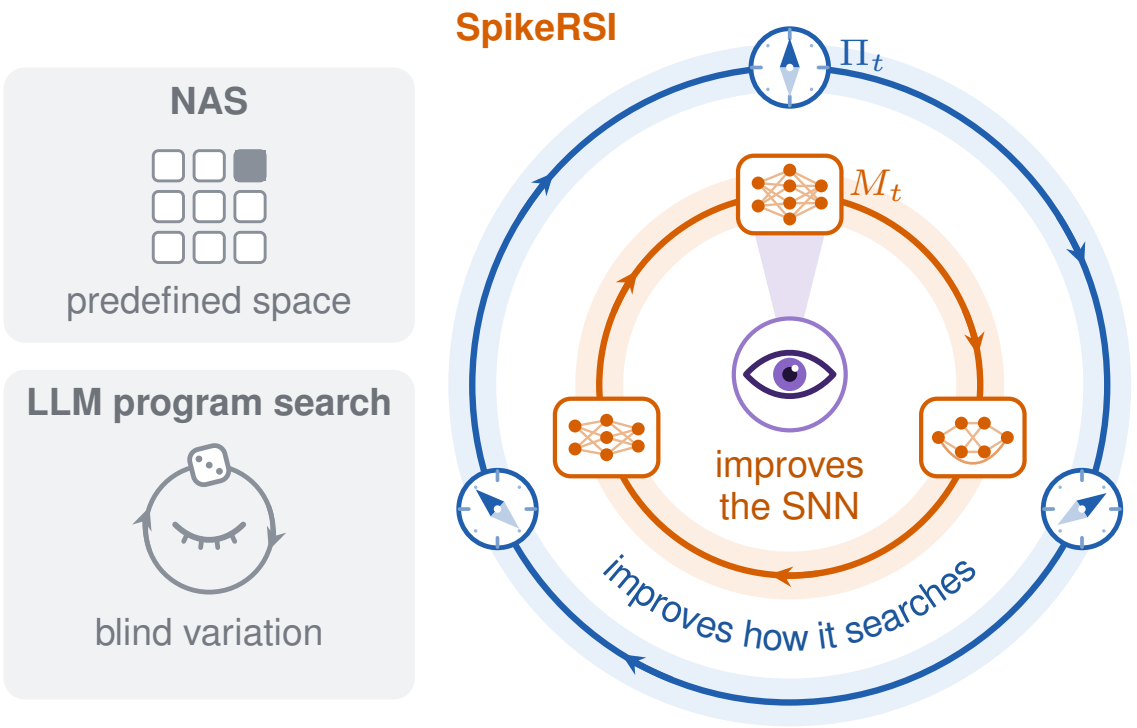
\begin{figure}[t]
  \centering
  {\sffamily
\begin{tikzpicture}[line cap=round, line join=round, >={Stealth[length=4.2pt, width=3.8pt]}]
\tikzset{
  lbl/.style={font=\scriptsize, align=center, inner sep=1pt},
  ttl/.style={font=\scriptsize\bfseries, inner sep=1pt},
  mth/.style={font=\scriptsize, inner sep=0.5pt},
}
\def\kx{1.36}%
\fill[cPriorF, rounded corners=4pt] (0,0.38) rectangle (2.72,2.2);
\node[ttl, text=cPrior!80!black, anchor=north] at (\kx,2.12) {NAS};
\foreach \i in {-1,0,1} \foreach \j in {-1,0,1}
  \draw[cPrior, fill=white, line width=0.55pt, rounded corners=1pt] (\kx+0.27*\i-0.1,1.28+0.27*\j-0.1) rectangle ++(0.2,0.2);
\fill[cPrior] (\kx+0.27-0.1,1.28+0.27-0.1) rectangle ++(0.2,0.2);
\node[lbl, text=cPrior!85!black, anchor=north] at (\kx,0.8) {predefined space};
\fill[cPriorF, rounded corners=4pt] (0,-1.98) rectangle (2.72,0.2);
\node[ttl, text=cPrior!80!black, anchor=north] at (\kx,0.12) {LLM program search};
\draw[cPrior, line width=0.9pt] (\kx,-0.85) circle (0.42);
\draw[->, cPrior, line width=0.9pt] ($(\kx,-0.85)+(200:0.42)$) arc (200:160:0.42);
\draw[->, cPrior, line width=0.9pt] ($(\kx,-0.85)+(20:0.42)$) arc (20:-20:0.42);
\icEyeClosed{(\kx,-0.85)}{cPrior}{0.45}
\icDie{(\kx,-0.43)}{cPrior}{0.7}
\node[lbl, text=cPrior!85!black, anchor=north] at (\kx,-1.4) {blind variation};

\def\cx{5.2}\def\cy{0.1}%
\def\ri{1.26}\def\ro{2.1}%
\def\ey{0.07}%
\node[ttl, text=cModel, anchor=west] at (2.95,2.45) {\method};
\draw[cProcF, line width=9pt] (\cx,\cy) circle (\ro);
\draw[cProc, line width=1.2pt] (\cx,\cy) circle (\ro);
\foreach \a in {148,32,-112} \draw[->, cProc, line width=1.2pt] ($(\cx,\cy)+(\a:\ro)$) arc (\a:\a-10:\ro);
\draw[cModelF, line width=9pt] (\cx,\cy) circle (\ri);
\draw[cModel, line width=1.2pt] (\cx,\cy) circle (\ri);
\foreach \a in {157,23,-82} \draw[->, cModel, line width=1.2pt] ($(\cx,\cy)+(\a:\ri)$) arc (\a:\a-14:\ri);
\fill[cSee!16] (\cx,\cy+\ey) -- ($(\cx,\cy+\ey)+(76:1.0)$) arc (76:104:1.0) -- cycle;
\node[circle, fill=white, draw=cSee!70, line width=0.8pt, minimum size=0.74cm] at (\cx,\cy+\ey) {};
\icEye{(\cx,\cy+\ey)}{cSee}{0.58}
\icNet{($(\cx,\cy)+(196:\ri)$)}{cModel}{0.95}{0}
\icNet{($(\cx,\cy)+(90:\ri)$)}{cModel}{0.95}{1}
\icNet{($(\cx,\cy)+(-16:\ri)$)}{cModel}{0.95}{2}
\icCompass{($(\cx,\cy)+(203:\ro)$)}{cProc}{0.95}{48}
\icCompass{($(\cx,\cy)+(90:\ro)$)}{cProc}{0.95}{0}
\icCompass{($(\cx,\cy)+(-23:\ro)$)}{cProc}{0.95}{-57}
\node[mth, text=cModel, anchor=west] at ($(\cx,\cy)+(90:\ri)+(0.36,0.06)$) {$M_t$};
\node[mth, text=cProc, anchor=west] at ($(\cx,\cy)+(90:\ro)+(0.3,0.08)$) {$\Pi_t$};
\node[lbl, text=cModel!90!black] at (\cx,\cy-0.66) {improves\\the SNN};
\path[decorate, decoration={text along path, text align=center, text color=cProc!90!black, text={|\scriptsize\sffamily|improves how it searches}}]
  ($(\cx,\cy)+(216:1.755)$) arc (216:324:1.755);
\end{tikzpicture}}
  \caption{\textbf{Existing search methods and \method.} \textbf{Left:} neural architecture search (NAS) explores a predefined space, and LLM-driven program search varies programs inside a fixed evolutionary loop. \textbf{Right:} in the inner loop, \method analyzes each trained SNN at the level of its spikes and improves the SNN $M_t$. In the outer loop, it improves its search procedure $\Pi_t$.}
  \label{fig:concept}
\end{figure}

Recursive self-improvement (RSI) starts from the idea that an AI system can design a better AI system, which can in turn design a better one~\cite{good1966,godelmachine2007}.
Language agents have made this idea practical in autonomous research loops, in which an agent improves a learning system through experiments~\cite{rsisurvey2026}.
In such a loop, RSI means improving both the systems that the loop designs and the procedure by which it designs them.
Agents have begun to design neural architectures in such loops~\cite{asiarch2025,aira2026}, mainly for conventional networks.
Spiking neural networks (SNNs) are ideal targets for RSI, because they respond quickly, serve diverse scenarios, offer a large design space, and train at low cost.
They compute with sparse, event-driven spikes and promise efficient inference on neuromorphic hardware~\cite{maass1997,roy2019,loihi2018}.
SNNs are deployed in diverse scenarios with different resource budgets, which call for different networks designed quickly.
Each design has to weigh accuracy against cost, measured in synaptic operations (SynOps), to fit the budget of its scenario.
This balance is hard to find, since architecture, neuron dynamics, surrogate gradients, and temporal processing jointly define a spiking model.
A change to one part shifts both accuracy and SynOps, and a score does not reveal why.
Compact SNNs train at low cost, so a research loop with RSI can meet these demands.
It can change any part of a spiking model, see where accuracy is lost and where SynOps are spent, and refine its procedure for each scenario.

Existing approaches to automated SNN design do not offer such a loop.
Neural architecture search for SNNs~\cite{snasnet2022,autosnn2022,spikedhs2022} explores a predefined space of cells and operations with a fixed algorithm, and the neuron model is usually fixed as well.
Program search with large language models (LLMs), as in FunSearch~\cite{funsearch2024} and EoH~\cite{eoh2024}, removes the predefined space.
OpenArchEvo~\cite{openarchevo2026} applies it to a block of a spiking sequence model with fixed leaky integrate-and-fire (LIF) neurons.
The LLM, however, serves as a variation operator inside a fixed evolutionary loop.
This loop decides which programs are varied, how candidates are tested, which ones survive, and how the budget is spent.
Informative experiments and reliable design rules for SNNs differ across datasets and resource constraints, and a procedure fixed in advance is unlikely to anticipate them.

In this work, we present \method, which brings recursive self-improvement to SNN design, as illustrated in \cref{fig:concept}.
An agent improves a complete spiking model over iterations, together with the procedure that produces the next candidates.
The agent performs a \emph{sighted search}, in which it inspects how a parent trained before designing each change.
Evolutionary search, in contrast, follows the scheme of blind variation and selective retention~\cite{campbell1960}.
Through \emph{spike-level reasoning}, the agent relates the input spike rate, SynOps, and number of time steps of each layer to the code.
With the training curves and the trained weights, it then locates the layers and mechanisms that limit a model.
The agent states each change as a falsifiable hypothesis and screens redesigns with short runs on the training split.
It also selects the model to build on and decides how many candidates to train in each iteration.
A change can alter any part of the model program, from a threshold to the neurons, the surrogate gradients, the temporal processing, and the architecture.
The procedure includes screening runs, design rules, and plans, and later iterations inherit and refine it.
\emph{Resource-aware objectives} weigh accuracy against SynOps.
A soft constraint trades one against the other, and a hard constraint caps SynOps.

We evaluate \method on DVS128 Gesture, CIFAR10-DVS, CIFAR-10, and CIFAR-100 under both constraints, with the same initial model, LLM, and budget of 100 trained candidates for all methods.
\method outperforms EoH, FunSearch, and OpenArchEvo on each dataset under both constraints.
Under the hard constraint, it improves the test accuracy of the initial model by 6.5 to 19.7 points and reaches 67.12\% on CIFAR-100, against 60.31\% for the strongest baseline.
Under the soft constraint, its selected models need 6\% to 13\% of the SynOps of the initial model.
Recursive self-improvement contributes to these gains, since refining the procedure improves the selected models.
On CIFAR10-DVS, as the objective weighs SynOps more heavily, the selected models shift from gaining accuracy to saving SynOps.
Starting from larger initial models with residual and transformer architectures on CIFAR10-DVS, \method improves their accuracy by 4.3 to 12.1 points under the hard constraint.

Our contributions are as follows.
\begin{itemize}
  \item We bring recursive self-improvement to SNN design. In \method, an agent improves both SNNs and the procedure that produces them.
  \item We introduce sighted search for SNNs, in which the agent derives its changes from spike-level reasoning about how a model trained. A change can alter any part of the model program, and the agent decides which models to build on and how to spend the budget.
  \item We optimize SNNs for resource-aware objectives, which weigh accuracy against SynOps under a soft or a hard constraint. Under both, \method outperforms three LLM-driven program search methods on four datasets, and on CIFAR10-DVS, its selected models follow changes in the trade-off.
\end{itemize}

\section{Related work}
\label{sec:related}

\paragraph{Recursive self-improvement.}
Good~\cite{good1966} argued that a machine able to design better machines would set off an intelligence explosion.
G\"{o}del machines~\cite{godelmachine2007} turn the argument into a program that rewrites any part of itself once it can prove the rewrite useful.
Agents built on LLMs pursue the idea with experiments instead of proofs.
STOP~\cite{stop2024} improves the scaffold that improves code, G\"{o}del Agent~\cite{godelagent2025} and SICA~\cite{sica2025} rewrite their own logic, and the Darwin and Huxley G\"{o}del Machines~\cite{dgm2026,hgm2025} grow archives of self-modified coding agents.
Further work searches over agent designs~\cite{adas2025} and makes the self-modification mechanism itself editable~\cite{hyperagents2026}.
Prompt and skill optimizers improve their own prompts or skills along with those of the agents they optimize~\cite{sepo2026,skillinf2026,metaskillevolve2026}.
These systems target agents and the prompts or skills that guide them.
\method applies RSI to SNN design, where each improvement is judged on both accuracy and SynOps.

\paragraph{LLM-driven program search.}
LLMs have become variation operators in evolutionary search over programs.
FunSearch~\cite{funsearch2024} pairs an LLM with an evaluator, EoH~\cite{eoh2024} evolves the ideas and code of heuristics together, and ReEvo~\cite{reevo2024} reflects on pairs of programs.
For neural architectures, EvoPrompting~\cite{evoprompting2023} evolves model code, GENIUS~\cite{genius2023} and LLMatic~\cite{llmatic2024} query an LLM inside a search loop, and RZ-NAS~\cite{rznas2025} adds reflection and zero-cost proxies.
OpenArchEvo~\cite{openarchevo2026} evolves the block of a spiking sequence model with an LLM, a performance predictor, and multi-objective selection, while the surrounding model and its LIF neurons stay fixed.
Agents also write and run machine learning experiments~\cite{aiscientist2024,aiscientistnature2026,aide2025} and discover neural architectures~\cite{asiarch2025,aira2026}.
NADER~\cite{nader2025} designs architectures with LLM agents in fixed roles, HypoExplore~\cite{hypoexplore2026} explores architecture hypotheses, and AgentNAS~\cite{agentnas2026} uses an LLM to define the space of a conventional search.
Moloshnikov \etal~\cite{moloshnikov2026} tune a component of a spiking classifier with LLM agents.
In these methods, a fixed algorithm or a fixed set of roles runs the search, even where the prompts that guide variation evolve, as in AlphaEvolve~\cite{alphaevolve2025}.
The evolutionary methods select programs by their scores, and the agents that analyze experiments target conventional networks or a part of a spiking model.
In \method, the agent runs the search, from spike-level reasoning and screening to selection and budget allocation, and also improves how it searches.

\paragraph{SNN design.}
Surrogate gradients made SNNs trainable by backpropagation~\cite{neftci2019,stbp2018}.
Later work introduced normalization and training schemes~\cite{tdbn2021,tet2022}, residual blocks~\cite{sew2021,msresnet2024}, spiking transformers~\cite{spikformer2023,sdt2023,sdtv22024,qkformer2024,spikingresformer2024}, and spiking attention~\cite{spikeattention2025,staasnn2025}.
Other work designs the neuron itself, with learnable time constants~\cite{plif2021}, gated dynamics~\cite{glif2022}, or ternary and integer-valued spikes~\cite{ternaryspike2024,spikeyolo2024} that Loihi 2 supports as graded spikes~\cite{orchard2021}.
Architecture search for SNNs~\cite{snnnassurvey2026} selects among predefined cells, operations, or surrogate functions~\cite{snasnet2022,autosnn2022,spikedhs2022,autospikformer2023}.
It adapts reinforcement-learning, evolutionary, and differentiable search~\cite{zoph2017,realevolution2019,darts2019} or scores candidates without training~\cite{snasnet2022}, sometimes with a penalty on spikes~\cite{autosnn2022}.
These advances come from human design or from searches over predefined spaces.
\method searches over complete model programs, including the neurons and the temporal processing.

\section{Method}
\label{sec:method}

\begin{figure*}[t]
  \centering
  {\sffamily
\begin{tikzpicture}[line cap=round, line join=round, >={Stealth[length=4pt, width=3.6pt]}]
\tikzset{
  ttl/.style={anchor=west, font=\footnotesize\bfseries, text=cInk, inner sep=0pt},
  tiny/.style={font=\scriptsize, inner sep=1pt},
  note/.style={font=\scriptsize\itshape, inner sep=1pt},
}
\newcommand{\slab}[5]{%
  \fill[cSee!#5!white!45!white] (#1,#2+#3/2) -- ++(0.2,0.14) -- ++(#4,0) -- ++(-0.2,-0.14) -- cycle;
  \fill[cSee!#5!white!72!black] (#1+#4,#2-#3/2) -- ++(0.2,0.14) -- ++(0,#3) -- ++(-0.2,-0.14) -- cycle;
  \fill[cSee!#5] (#1,#2-#3/2) rectangle ++(#4,#3);
  \draw[cSee!70!black, line width=0.35pt] (#1,#2-#3/2) rectangle ++(#4,#3) (#1,#2+#3/2) -- ++(0.2,0.14) -- ++(#4,0) -- ++(0,-#3) -- ++(-0.2,-0.14);}
\newcommand{\spikes}[4]{%
  \foreach \l in {0,1,2} {
    \draw[cInk!35, line width=0.35pt] (#1,#3-0.2+0.2*\l) -- (#2,#3-0.2+0.2*\l);
    \foreach \b in {0,...,7} {
      \pgfmathparse{mod(\b*0.618+\l*0.37,1)<#4 ? 1 : 0}
      \ifnum\pgfmathresult=1
        \draw[cInk!80, line width=0.55pt] ({#1+(#2-#1)*(\b+0.5)/8},#3-0.2+0.2*\l-0.065) -- ++(0,0.13);
      \fi}}}

\node[ttl] at (0,5.3) {Archive};
\node[tiny, anchor=west, text=cInk!80] at (1.35,5.3) {budget};
\foreach \i in {0,...,11} {
  \ifnum\i<8 \fill[cInk!65, rounded corners=0.5pt] (2.36+0.162*\i,5.24) rectangle ++(0.12,0.12);
  \else \draw[cInk!55, line width=0.45pt, rounded corners=0.5pt] (2.36+0.162*\i,5.24) rectangle ++(0.12,0.12); \fi
}
\def\ox{0.55}\def\oy{0.85}
\draw[->, cInk!70, line width=0.7pt] (\ox,\oy) -- (4.2,\oy) node[tiny, anchor=north east, text=cInk] at (4.2,\oy-0.04) {SynOps $S$};
\draw[->, cInk!70, line width=0.7pt] (\ox,\oy) -- (\ox,4.95) node[tiny, rotate=90, anchor=south east, text=cInk] at (\ox-0.04,4.95) {accuracy $A$};
\fill[cModelF] (\ox+0.03,1.67) rectangle (3.08,4.6);
\node[tiny, anchor=north west, text=cModel!75, font=\scriptsize\itshape] at (\ox+0.06,4.58) {improve on $M_0$};
\draw[cModel!80!black, line width=0.6pt, dash pattern=on 2pt off 1.5pt] (3.55,\oy) -- (3.55,4.75) node[tiny, anchor=south, text=cModel!80!black] {cap $C$};
\fill[cPrior!25] (3.08,1.33) rectangle (3.42,1.67);
\foreach \p in {(3.85,2.25),(3.7,1.2),(2.45,1.25),(3.95,3.1),(1.75,1.45),(2.9,1.05)} \fill[cPrior!70] \p circle (0.055);
\foreach \p in {(1.3,2.15),(1.95,2.6),(2.55,3.05),(2.95,2.45),(1.15,1.85),(2.35,2.2)} \fill[cModel!45] \p circle (0.055);
\draw[cModel, line width=1pt] (0.95,2.45) -- (1.5,3.1) -- (2.15,3.6) -- (2.95,3.95);
\foreach \p in {(0.95,2.45),(1.5,3.1),(2.15,3.6),(2.95,3.95)} \fill[cModel] \p circle (0.065);
\draw[cGold!85!black, line width=1pt] (2.15,3.6) circle (0.14);
\node[tiny, anchor=south east, text=cGold!70!black] at (2.08,3.68) {parent};
\node[tiny, anchor=north west, text=cModel] at (1.55,3.02) {front};
\node[diamond, fill=cPrior, inner sep=1.6pt] at (3.25,1.5) {};
\node[tiny, anchor=north, text=cPrior!70!black] at (3.25,1.3) {$M_0$};
\draw[->, cGold!80!black, line width=0.9pt] (2.28,3.52) to[out=-35, in=180] (4.92,2.95);

\node[ttl] at (4.75,5.3) {Sighted search};
\fill[cPrior!35] (5.0,2.3) -- ++(0.12,0.09) -- ++(0,1.3) -- ++(-0.12,-0.09) -- cycle;
\draw[cPrior!80!black, line width=0.35pt] (5.0,2.3) -- ++(0.12,0.09) -- ++(0,1.3) -- ++(-0.12,-0.09) -- cycle;
\spikes{5.2}{5.68}{2.95}{0}
\slab{5.72}{2.95}{1.5}{0.16}{38}
\spikes{6.1}{6.7}{2.95}{0.49}
\slab{6.74}{2.95}{1.25}{0.16}{88}
\spikes{7.12}{7.7}{2.95}{0.40}
\slab{7.74}{2.95}{1.0}{0.16}{24}
\spikes{8.12}{8.62}{2.95}{0.41}
\slab{8.66}{2.95}{0.75}{0.12}{12}
\spikes{8.99}{9.38}{2.95}{0.27}
\slab{9.42}{2.95}{0.42}{0.1}{7}
\foreach \x/\y/\n in {5.8/2.08/conv1, 6.82/2.2/conv2, 7.82/2.33/conv3, 8.72/2.45/fc, 9.47/2.62/readout}
  \node[tiny, anchor=north, text=cInk!75] at (\x,\y) {\n};
\draw[cSee!55, line width=0.5pt] (6.15,3.27) -- (6.53,4.06) (6.98,3.27) -- (7.37,4.06);
\draw[cSee, line width=0.9pt, fill=cSee, fill opacity=0.07] (6.57,2.95) circle (0.44);
\fill[white] (6.95,4.45) circle (0.56);
\begin{scope}
  \clip (6.95,4.45) circle (0.56);
  \foreach \r [count=\l from 0] in {4.72,4.52,4.32,4.12} {
    \draw[cInk!30, line width=0.4pt] (6.35,\r) -- (7.55,\r);
    \foreach \b in {0,...,8} {
      \pgfmathparse{mod(\b*0.618+\l*0.29,1)<0.49 ? 1 : 0}
      \ifnum\pgfmathresult=1 \draw[cSee!85!black, line width=0.9pt] (6.5+0.115*\b,\r-0.07) -- ++(0,0.14); \fi}}
\end{scope}
\draw[cSee, line width=1pt] (6.95,4.45) circle (0.56);
\icEye{(5.78,4.55)}{cSee}{0.5}
\fill[cSee, opacity=0.13] (6.02,4.6) -- (6.42,4.86) -- (6.42,4.08) -- cycle;
\node[tiny, anchor=west, text=cSee!90!black, align=left] at (7.6,4.6) {conv2: 56\% of SynOps};
\node[tiny, anchor=west, text=cSee!90!black, align=left] at (7.6,4.32) {input spike rate 49\%};
\node[tiny, anchor=south, text=cInk] at (10.6,3.95) {accuracy (\%)};
\fill[cSee!30] (10.12,2.4) rectangle ++(0.28,1.6*0.794);
\fill[cSee] (10.8,2.4) rectangle ++(0.28,1.6*0.543);
\node[tiny, anchor=south, text=cInk!80] at (10.26,2.4+1.27) {79};
\node[tiny, anchor=south, text=cInk!80] at (10.94,2.4+0.87) {54};
\node[tiny, anchor=north, text=cInk!75] at (10.26,2.37) {train};
\node[tiny, anchor=north, text=cInk!75] at (10.94,2.37) {val.};
\icCompass{(5.4,1.0)}{cProc}{0.7}{0}
\node[tiny, anchor=east, text=cProc] at (5.15,1.0) {$\Pi_t$};
\draw[->, cSee!80!black, line width=0.8pt] (6.3,2.58) to[out=-100, in=90] (6.5,1.26);
\draw[->, cInk!55, line width=0.7pt] (5.7,1.0) -- (6.17,1.0);
\foreach \x/\v in {6.5/1, 7.08/2, 7.66/0} \icNet{(\x,1.0)}{cModel}{0.6}{\v}
\icPencil{(8.0,1.28)}{cModel}{0.55}{-35}
\node[note, anchor=south, text=cModel] at (7.2,1.26) {redesigns};
\draw[->, cInk!55, line width=0.7pt] (8.06,1.0) -- (8.56,1.0);
\begin{scope}[shift={(8.7,0.74)}]
  \draw[cPrior!70, line width=0.45pt] (0,0) -- (0.62,0) (0,0) -- (0,0.55);
  \draw[cPrior, line width=0.8pt] (0,0.05) .. controls (0.12,0.3) and (0.3,0.42) .. (0.6,0.47);
  \draw[cScreen, line width=1.2pt] (0,0.05) .. controls (0.12,0.25) and (0.3,0.34) .. (0.6,0.38);
\end{scope}
\node[note, anchor=south, text=cScreen] at (9.01,1.32) {screening};
\draw[->, cInk!55, line width=0.7pt] (9.47,1.0) -- (9.97,1.0);
\icChip{(10.38,1.0)}{cEval}{0.95}
\node[note, anchor=south, text=cEval] at (10.38,1.27) {evaluate};
\draw[->, cEval, line width=1.1pt] (10.38,0.74) to[out=-90, in=0] (9.83,0.3) -- (3.15,0.3) to[out=180, in=-90] (2.6,0.86);
\node[tiny, text=cEval!85!black, anchor=south] at (6.6,0.33) {$A$ and $S$};

\node[ttl] at (11.95,5.3) {Refining the procedure};
\node[tiny, anchor=north, text=cInk!80] at (12.75,3.6) {short screening};
\node[tiny, anchor=north, text=cInk!80] at (14.75,3.6) {full training};
\draw[cInk!15, line width=0.5pt] (12.75,3.65) -- (12.75,4.75) (14.75,3.65) -- (14.75,4.75);
\draw[cPrior, line width=1.6pt] (12.75,4.5) to[out=0, in=180] (14.75,3.9);
\draw[cModel, line width=2pt] (12.75,3.9) to[out=0, in=180] (14.75,4.5);
\foreach \p/\c in {{(12.75,4.5)}/cPrior, {(14.75,3.9)}/cPrior, {(12.75,3.9)}/cModel, {(14.75,4.5)}/cModel}
  \fill[\c, draw=white, line width=0.6pt] \p circle (0.08);
\node[tiny, anchor=west, text=cModel] at (14.88,4.5) {redesign\ \ $+2.8$};
\node[tiny, anchor=west, text=cPrior!80!black] at (14.88,3.9) {parent};
\node[tiny, anchor=east, text=cModel] at (12.62,3.9) {$-0.9$};
\node[note, text=cScreen, anchor=south] at (13.75,4.62) {misranked};
\draw[->, cProc, line width=0.9pt] (13.75,3.25) -- (13.75,2.78) node[tiny, midway, anchor=west, text=cProc!90!black] {$\Pi_t \rightarrow \Pi_{t+1}$};
\fill[white, rounded corners=3pt, blur shadow={shadow blur steps=5, shadow xshift=0.3pt, shadow yshift=-0.6pt, shadow opacity=20}] (12.15,1.28) rectangle (16.75,2.68);
\begin{scope}
  \clip[rounded corners=3pt] (12.15,1.28) rectangle (16.75,2.68);
  \fill[cProcF] (12.15,2.33) rectangle (16.75,2.68);
  \fill[red!7] (12.15,1.93) rectangle (16.75,2.21);
  \fill[cEvalF] (12.15,1.63) rectangle (16.75,1.91);
\end{scope}
\draw[cProc!45, line width=0.5pt, rounded corners=3pt] (12.15,1.28) rectangle (16.75,2.68);
\foreach \a in {0,45,...,315} \draw[cProc, line width=1.1pt] (12.38,2.505) -- ++(\a:0.085);
\fill[cProc] (12.38,2.505) circle (0.058); \fill[white] (12.38,2.505) circle (0.024);
\node[tiny, anchor=west, text=cProc!90!black] at (12.52,2.5) {screening code};
\node[font=\scriptsize\ttfamily, anchor=west, text=red!60!black, inner sep=1pt] at (12.3,2.07) {- epochs = 16};
\node[font=\scriptsize\ttfamily, anchor=west, text=cEval!85!black, inner sep=1pt] at (12.3,1.77) {+ epochs = 30};
\node[font=\scriptsize\ttfamily, anchor=west, text=cInk!55, inner sep=1pt] at (12.3,1.45) {\# a filter, not proof};
\draw[->, cProc, line width=1pt, dash pattern=on 2.4pt off 1.6pt] (12.15,1.98) -- (9.46,1.98) to[out=180, in=90] (9.01,1.58);
\node[note, text=cProc!90!black, anchor=north] at (11.2,1.91) {next iterations};
\end{tikzpicture}}
  \caption{\textbf{Overview of \method.} \textbf{Left:} the agent selects a parent from the Pareto front of the archive. The dashed line marks the cap $C$ of the hard constraint, and filled squares count the spent budget. \textbf{Center:} the agent analyzes the parent at the level of its spikes and screens redesigns, and bars compare the training and validation accuracy of the parent. The evaluator trains the candidates and reports their validation $A$ and $S$. \textbf{Right:} a short screening run misranks a redesign, so the agent refines its procedure $\Pi_t$ by lengthening the screening runs. The example comes from the search on CIFAR-100 under the soft constraint.}
  \label{fig:overview}
\end{figure*}
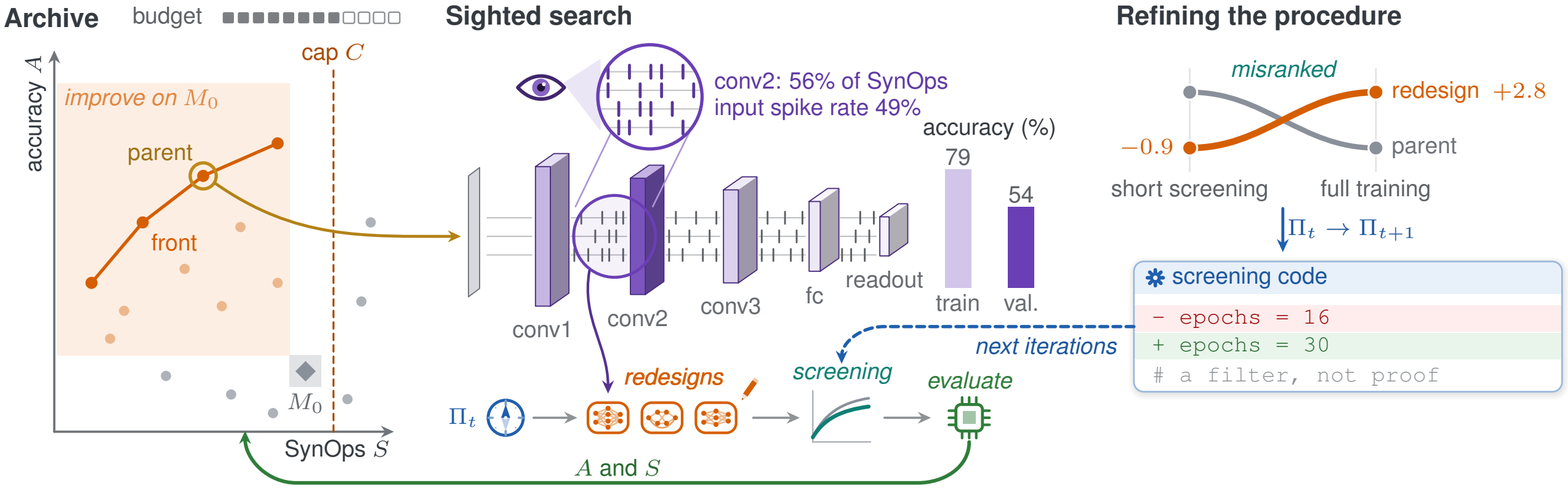

\method treats SNN design as an optimization that an agent both runs and improves.
After setting up the problem, we define the resource-aware objectives that this optimization pursues.
We then present sighted search, in which the agent derives its changes from spike-level reasoning about how a parent trained.
Finally, we describe recursive self-improvement, in which the agent refines the procedure $\Pi_t$ that produces the candidates.

\subsection{Problem setup}
\label{sec:problem}

Given an initial model $M_0$ and a budget of $N$ candidates, the goal is a model with the best test score $R$, which \cref{sec:objectives} defines under a soft or a hard constraint.
Candidates are models that an evaluator trains from scratch, and the search returns one of them as the selected model $M^\star$.

\paragraph{Models as programs.}
We represent an SNN as a model program $M$, the source code that builds the network and returns class logits for an input with $T$ time steps.
The program defines the architecture, the neuron dynamics and their surrogate gradients, the temporal processing, and the readout, so a candidate may change any of them.
For instance, the LIF neurons of $M_0$ follow the discrete-time model of SpikingJelly~\cite{spikingjelly2023}
\begin{equation}
  \begin{aligned}
    h_n &= u_{n-1} + \tfrac{1}{\tau}\left(x_n - u_{n-1}\right),\\
    s_n &= \Theta\left(h_n - \vartheta\right),\qquad u_n = h_n\left(1 - s_n\right),
  \end{aligned}
  \label{eq:lif}
\end{equation}
where $x_n$ is the input at time step $n$, $h_n$ and $u_n$ are the membrane potentials before and after the reset, respectively, $\tau$ is the time constant, $\vartheta$ is the threshold, $\Theta$ is the Heaviside step function, and $s_n\in\{0,1\}$ is the spike.
Training replaces the derivative of $\Theta$ with a surrogate gradient~\cite{neftci2019,stbp2018}.

\paragraph{Spiking constraints.}
Since a program could pass real-valued activations between its layers, the evaluator checks three constraints that keep the hidden layers communicating through spikes.
Only convolutional and linear layers hold synaptic weights, so that SynOps counted in these layers cover all synapses.
Each such layer between the first and the readout receives integer spikes $s\in\{-L,\dots,L\}$, which extend the binary spikes of \cref{eq:lif} to ternary and graded spikes~\cite{spikeyolo2024,orchard2021}.
The readout receives such spikes or their averages over time steps or positions.

\paragraph{Roles of the data.}
On the training split, the agent analyzes the data, runs experiments, and reads the training curves and trained weights of each candidate.
The evaluator reports the accuracy and SynOps of each candidate on the validation split, averaged over several training seeds.
These results guide the choice of parents and determine the selected model.
The test split scores the selected model after the search.

\subsection{Resource-aware objectives}
\label{sec:objectives}

An SNN is useful when it is accurate at a cost that its deployment can afford.
\method therefore optimizes SNNs for resource-aware objectives, which jointly account for the accuracy of a model and the synaptic operations it spends.
A task sets the trade-off between the two, from a hard cap on SynOps to a soft exchange rate, and the agent adapts autonomously to each such optimization scenario.
In this way, \method designs SNNs that are efficient and fit the requirements of each task.

\paragraph{Synaptic operations.}
We measure the cost of a model $M$ by its SynOps $S(M)$ per sample, the effective synaptic operations of NeuroBench~\cite{neurobench2025}.
$S(M)$ counts the products of nonzero inputs and nonzero weights in all convolutional and linear layers over all time steps, so sparse spiking lowers it.
Biases, normalization, pooling, and neuron updates are not counted.
Our counting rule sums the accumulates for inputs in $\{-1,0,1\}$ and the multiply-accumulates for other inputs.
Graded and binary spikes thus cost the same, as on Loihi 2~\cite{orchard2021}, which computes synaptic activations from graded spikes.
The per-layer terms of $S(M)$ show the agent where a model spends SynOps and where it can save them.

\paragraph{Score.}
To express these trade-offs in one number, we score a model as MnasNet~\cite{mnasnet2019} does, scaling its accuracy $A(M)$ by a power of its SynOps relative to a reference $C$,
\begin{equation}
  R(M) = A(M)\left(\frac{S(M)}{C}\right)^{w},\quad
  w=\begin{cases}\alpha, & S(M)\le C,\\ \beta, & S(M)> C.\end{cases}
  \label{eq:objective}
\end{equation}
The soft constraint takes $C$ as the SynOps of $M_0$ and sets $\alpha=\beta=-0.07$, so that halving the SynOps is worth about 5\% of the accuracy.
The hard constraint sets $\alpha=0$ and $\beta\to-\infty$ with a cap $C$ on SynOps, so the score is the accuracy of a model within the cap.

\subsection{Sighted search}
\label{sec:sighted}

\begin{algorithm}[t]
  \caption{\method}
  \label{alg:loop}
  \small
  \begin{algorithmic}[1]
    \Require initial model $M_0$, budget $N$, initial procedure $\Pi_0$
    \Ensure selected model $M^\star$
    \State $\mathcal{H}_0 \gets \{M_0\}$ with its evaluation, $t \gets 0$
    \While{fewer than $N$ candidates have been created}
      \State inspect $\mathcal{H}_t$ and diagnose the parent $M_t$ with $\Pi_t$
      \State hypothesize and screen redesigns with $\Pi_t$
      \State create candidates from $M_t$, each with a proposal
      \State evaluate the candidates and add them to $\mathcal{H}_t$ to form $\mathcal{H}_{t+1}$
      \State select the next parent $M_{t+1}$
      \State refine $\Pi_t$ into $\Pi_{t+1}$ with the results
      \State $t \gets t+1$
    \EndWhile
    \State \Return $M^\star$, the candidate with the best validation score $R$
  \end{algorithmic}
\end{algorithm}

Campbell~\cite{campbell1960} described discovery as blind variation and selective retention, in which variants arise without foresight of their success and selection keeps those that work.
\method makes the search sighted in the sense of Simonton~\cite{simonton2011}, in which variants arise with foresight of their success.
The agent designs changes from the training results of the parent, such as the input spike rate and SynOps of each layer.
It also decides how to test each change and which models to build on.
The optimization thus targets the diagnosed causes of lost accuracy and spent SynOps, which may lie in any part of the model program.
Algorithm~\ref{alg:loop} summarizes the search, and \cref{fig:overview} illustrates an iteration.

\paragraph{Spike-level reasoning.}
The agent diagnoses the parent at the level of its spikes to find where it loses accuracy and spends SynOps.
Per-layer statistics on the training split give the SynOps of each layer, the spike rate of its input, and the number of time steps it processes.
By relating each statistic to the code that produces it and to the counting rule, the agent finds where the same information could cost fewer SynOps.
Training curves show how the parent fits the training data, and the outcomes of its earlier children show which hypotheses have failed.
When these results leave a question open, the agent analyzes the training data or the trained weights, or runs a short training experiment.

\paragraph{Falsifiable hypotheses.}
From the diagnosis, the agent forms falsifiable hypotheses, each stated in a proposal with its change and the predicted effect on each objective.
A hypothesis can be a single change, a combination of changes that earlier results support, or a redesign that rebuilds the model around a different architecture.
Each iteration includes at least one redesign, so that the search reaches beyond small edits of the parent.
Before a redesign becomes a candidate, the agent screens it and a few variants, training them briefly on part of the training split and comparing their accuracy and SynOps on the rest.
After the evaluator trains the candidates, the agent checks their validation results, training curves, and per-layer statistics against the predictions.

\paragraph{Pareto selection.}
The archive $\mathcal{H}_t$ holds each candidate with its proposal and validation results, together with the earlier decisions.
Its Pareto front in accuracy and SynOps guides the choice of parents.
The front holds the candidates that improve on the initial model beyond a noise tolerance, the standard deviation of the initial model across seeds.
Under the hard constraint, only SynOps above the cap count, so this front reduces to the most accurate models within the cap.
Under the soft constraint, the agent draws parents from different parts of the front, including the most accurate and the cheapest models, so that the whole front advances.
The agent also allocates the budget, deciding how many candidates each iteration creates and from which parent.
The search returns the candidate with the best validation score $R$ as the selected model.

\subsection{Recursive self-improvement}
\label{sec:procedure}

The procedure $\Pi_t$ is the way the agent carries out the steps of iteration $t$.
It includes the analyses and screening runs that the agent performs, the design rules that the agent trusts, and the plan for the next candidates.
The agent improves $\Pi_t$ together with the models, so \method improves both the SNNs and the way it designs them, as RSI requires.

A procedure written in advance is unlikely to suit all searches.
A screening run can rank redesigns differently from full training, and a design rule can fail.
Whether either happens depends on the dataset, the constraint, and the models that the search has reached.
\method therefore refines $\Pi_t$ with the results of the current search, so that its design process adapts to each task autonomously and fits the task as the search proceeds.
Since each candidate costs a full training, a better procedure spends the budget on stronger candidates.
Later iterations inherit each refinement, so a gain in the procedure can speed up later gains in the models, which is the compounding that RSI seeks.

The evaluation that scores the candidates of iteration $t$ also tests the procedure that produced them.
When full training reverses the ranking of a screening run, the agent changes its screening runs, for instance by lengthening them as in \cref{fig:overview}.
When a prediction fails, the agent retires the rule behind it, and when a rule holds across candidates, the agent applies it in later redesigns.
The refined procedure $\Pi_{t+1}$ then produces the candidates of iteration $t+1$.
This self-improvement takes place within a search.

Each search starts from an initial procedure $\Pi_0$ that we provide, and refinement builds on it.
$\Pi_0$ sets out the steps of an iteration, the analyses that diagnose a parent from its training results, and the rules for judging noisy results.

\section{Experiments}
\label{sec:experiments}

We evaluate \method on two event-based and two static image classification datasets under the hard and the soft constraint, and we compare it with LLM-driven program search.
We then trace the dynamics of recursive self-improvement, test its role with an ablation, and examine the designs that spike-level reasoning finds.
Finally, we test its generality across trade-offs and initial models.

\begin{table*}[t]
  \centering
  \caption{\textbf{Main results.} Test results of the model that each search selects, averaged over the training seeds, with their standard deviation in subscripts. $A$ is the accuracy, and $S$ is the SynOps relative to the cap under the hard constraint and to the initial model under the soft constraint. $R$ is the score of \cref{eq:objective}, which can exceed 100 because it rewards SynOps below those of the initial model. Bold marks the best $A$ under the hard constraint and the best $R$ under the soft constraint, and underlining marks the second best.}
  \label{tab:main}
  \footnotesize
  \setlength{\tabcolsep}{5.2pt}
\begin{tabular}{l cc cc cc cc}
\toprule
\multirow{2}{*}{Hard constraint} & \multicolumn{2}{c}{DVS128 Gesture} & \multicolumn{2}{c}{CIFAR10-DVS} & \multicolumn{2}{c}{CIFAR-10} & \multicolumn{2}{c}{CIFAR-100} \\
\cmidrule(lr){2-3}\cmidrule(lr){4-5}\cmidrule(lr){6-7}\cmidrule(lr){8-9}
 & $A$ (\%) $\uparrow$ & $S$ (\%) & $A$ (\%) $\uparrow$ & $S$ (\%) & $A$ (\%) $\uparrow$ & $S$ (\%) & $A$ (\%) $\uparrow$ & $S$ (\%) \\
\midrule
Initial model & 81.74$_{\pm1.31}$ & -- & 61.00$_{\pm0.36}$ & -- & 79.81$_{\pm0.78}$ & -- & 47.39$_{\pm0.78}$ & -- \\
\midrule
EoH~\cite{eoh2024} & 85.28$_{\pm1.19}$ & 22 & 64.13$_{\pm0.75}$ & 98 & 85.40$_{\pm0.17}$ & 36 & 58.19$_{\pm0.50}$ & 61 \\
FunSearch~\cite{funsearch2024} & \underline{87.22}$_{\pm1.44}$ & 50 & \underline{65.20}$_{\pm0.70}$ & 55 & \underline{86.58}$_{\pm0.08}$ & 42 & \underline{60.31}$_{\pm0.13}$ & 95 \\
OpenArchEvo~\cite{openarchevo2026} & 81.32$_{\pm2.79}$ & 94 & 64.20$_{\pm0.66}$ & 69 & 84.60$_{\pm0.10}$ & 29 & 57.02$_{\pm0.10}$ & 66 \\
\oursrow \method (ours) & \textbf{90.07}$_{\pm0.47}$ & 87 & \textbf{67.50}$_{\pm1.47}$ & 93 & \textbf{90.05}$_{\pm0.11}$ & 97 & \textbf{67.12}$_{\pm0.27}$ & 99 \\
\shadedbottomrule
\end{tabular}

\vspace{0.5em}

\setlength{\tabcolsep}{3.9pt}
\begin{tabular}{l ccc ccc ccc ccc}
\toprule
\multirow{2}{*}{Soft constraint} & \multicolumn{3}{c}{DVS128 Gesture} & \multicolumn{3}{c}{CIFAR10-DVS} & \multicolumn{3}{c}{CIFAR-10} & \multicolumn{3}{c}{CIFAR-100} \\
\cmidrule(lr){2-4}\cmidrule(lr){5-7}\cmidrule(lr){8-10}\cmidrule(lr){11-13}
 & $R\,\uparrow$ & $A$ (\%) & $S$ (\%) & $R\,\uparrow$ & $A$ (\%) & $S$ (\%) & $R\,\uparrow$ & $A$ (\%) & $S$ (\%) & $R\,\uparrow$ & $A$ (\%) & $S$ (\%) \\
\midrule
Initial model & 81.74$_{\pm1.25}$ & 81.74 & 100 & 61.00$_{\pm0.39}$ & 61.00 & 100 & 79.81$_{\pm0.80}$ & 79.81 & 100 & 47.39$_{\pm0.78}$ & 47.39 & 100 \\
\midrule
EoH~\cite{eoh2024} & 96.17$_{\pm3.76}$ & 77.78 & 5 & \underline{69.18}$_{\pm1.70}$ & 58.00 & 8 & 89.41$_{\pm0.25}$ & 78.59 & 16 & 58.60$_{\pm0.25}$ & 57.59 & 78 \\
FunSearch~\cite{funsearch2024} & \underline{97.43}$_{\pm2.32}$ & 84.58 & 13 & 67.79$_{\pm0.61}$ & 66.37 & 74 & 86.31$_{\pm0.68}$ & 85.21 & 83 & 61.57$_{\pm0.26}$ & 62.65 & 128 \\
OpenArchEvo~\cite{openarchevo2026} & 96.52$_{\pm2.06}$ & 86.04 & 19 & 66.54$_{\pm1.13}$ & 64.33 & 62 & \underline{92.92}$_{\pm0.56}$ & 83.07 & 20 & \underline{63.42}$_{\pm0.20}$ & 58.40 & 31 \\
\oursrow \method (ours) & \textbf{101.99}$_{\pm2.18}$ & 84.44 & 7 & \textbf{72.23}$_{\pm2.55}$ & 59.57 & 6 & \textbf{95.86}$_{\pm0.42}$ & 83.10 & 13 & \textbf{68.55}$_{\pm0.57}$ & 58.29 & 10 \\
\shadedbottomrule
\end{tabular}

\end{table*}

\subsection{Experimental setup}
\label{sec:setup}

\paragraph{Datasets.}
DVS128 Gesture~\cite{dvsgesture2017} and CIFAR10-DVS~\cite{cifar10dvs2017} contain event-camera recordings of 11 gestures and of the CIFAR-10 images, respectively.
We split each recording into $T=4$ frames with equal numbers of events.
For the static images of CIFAR-10 and CIFAR-100~\cite{cifar2009}, the network receives the same image at each of the $T=4$ time steps, which is known as direct coding.

\paragraph{Initial model and objectives.}
The initial model is the spiking LeNet~\cite{lenet1998} of the SOUL toolkit~\cite{soul2025}.
It has three convolutional layers and a hidden linear layer of LIF neurons, followed by a readout on spike counts averaged over time.
The model needs about $10^{7}$ SynOps per sample.
The spiking constraints allow spike levels up to $L=4$.
Under the hard constraint, the cap $C$ is the SynOps of the initial model rounded up to a multiple of $10^{6}$, which is 3\% to 6\% above them.
A model can thus gain accuracy only by spending about the same SynOps better.

\paragraph{Baselines.}
We compare with FunSearch~\cite{funsearch2024}, EoH~\cite{eoh2024}, and OpenArchEvo~\cite{openarchevo2026}, which evolve programs with an LLM as the variation operator.
All methods search over complete model programs with the same initial model, LLM, and budget of 100 trained candidates.
They also share the task description, the spiking constraints, the training recipe, and the evaluator.

\paragraph{Implementation.}
The LLM is GPT-6.1 Sol~\cite{gpt61sol}, and the agent runs in the Codex CLI~\cite{codexcli2025}.
Each candidate is trained with three training seeds, or five on DVS128 Gesture.
Test results are means over these seeds.
Appendices~\ref{app:impl} to~\ref{app:resources} of the supplementary material list the splits, the recipes, the baselines, and the LLM usage.
Appendix~\ref{app:texts} gives the initial procedure and the task description.

\subsection{Main results}
\label{sec:main}
To test whether \method designs better SNNs than LLM-driven program search, we compare the models that the searches select on four datasets under both constraints.

\paragraph{Hard constraint.}
In the upper block of \cref{tab:main}, \method attains the highest test accuracy on all four datasets.
It exceeds the initial model by 6.5 to 19.7 points and the strongest baseline by 2.3 to 6.8 points.
The margin is largest on CIFAR-100, with 67.12\% against 60.31\% for FunSearch.
While several baselines leave much of the cap unused, \method spends 87\% to 99\% of it.
The agent finds the layers that waste SynOps and moves the saved SynOps to where they add accuracy, and \cref{sec:designs} gives an example.
With spike-level reasoning, \method treats the budget as a design variable and turns the same cap into higher accuracy than LLM-driven program search.

\paragraph{Soft constraint.}
The lower block of the table ranks \method first in score on all four datasets, and its selected models need 6\% to 13\% of the SynOps of the initial model.
On CIFAR-100, the selected model is also 10.9 points more accurate than the initial model.
At similar SynOps, \method is more accurate than the baselines.
On DVS128 Gesture, for example, EoH reaches 77.78\% at 5\% of the SynOps, against 84.44\% at 7\% for \method.
At similar accuracy, it needs fewer SynOps, with 13\% against 20\% for OpenArchEvo on CIFAR-10.
The agent cuts SynOps where they concentrate, such as in a first layer that processes four copies of the same image, a case that \cref{sec:case} traces.
In short, \method reduces the cost of an SNN by an order of magnitude while keeping its accuracy close to or above that of the initial model.
Under the two constraints, the resource-aware objectives steer \method to the needs of each deployment.

\subsection{Dynamics of recursive self-improvement}
\label{sec:case}

\begin{figure*}[t]
  \centering
  \input{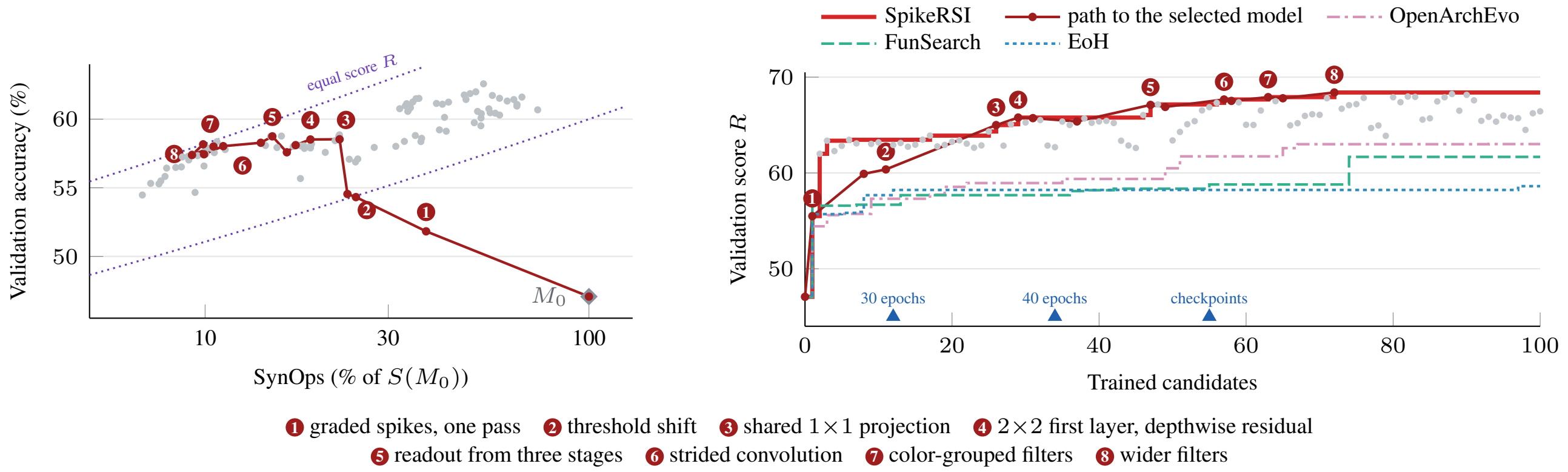}
  \caption{\textbf{Dynamics of recursive self-improvement on CIFAR-100 under the soft constraint.} \textbf{Left:} validation accuracy and SynOps of all candidates and the path from the initial model $M_0$ to the selected model. Along each dotted curve, the score $R$ is constant. The upper curve passes through the selected model, and the lower one marks $R=60$. \textbf{Right:} best validation score of each method against the number of trained candidates, the scores of all candidates of \method, and the score along the path. Numbers mark eight steps of the path, and triangles mark refinements of the screening runs.}
  \label{fig:case}
\end{figure*}
To see how \method improves the models and the procedure together, \cref{fig:case} traces the search on CIFAR-100 under the soft constraint along the path from the initial model to the selected model.
The searches in all settings appear in Appendix~\ref{app:search}.

\paragraph{Cheaper models serve as stepping stones.}
\method improves the model in steps that build on one another, and Appendix~\ref{app:case} lists the observation behind each numbered step.
In step 1, the agent observed that the first convolution spent two thirds of the SynOps on four copies of the same image, and it switched to graded spikes with each layer computed once.
Step 2 shifted a threshold to sparsify the input of the second convolution, which carried 56\% of the SynOps at an input spike rate of 49\%.
After step 1, the agent built mostly on the cheapest model of the Pareto front, which often scored below the best model at that time.
From step 3 on, the path kept the accuracy near 58\% and lowered the SynOps from 22\% to 10\% of the initial model.
Steps that cut SynOps at a small loss of accuracy were followed by steps that recovered it.
Five of the six new best scores on the path after step 1 came from such cheaper parents, which served as stepping stones~\cite{dgm2026}.
By building on models across the front, not only on the best one, \method turns temporary losses into later gains.

\paragraph{Procedure gains become model gains.}
\method refines its procedure while it improves the model.
\Cref{fig:overview} illustrates an early misranking and the refinement that followed.
A screening run ranked the parent above a redesign, but in full training the redesign was 2.8 points more accurate.
The redesign fitted the training data less closely than its parent but generalized better, and the agent concluded that screening is a filter rather than proof.
From then on, it lengthened the screening runs from 16 to 30 and later 40 epochs and trained them on more images.
Steps 3 to 8 of the path were chosen with these longer screening runs, and step 3 adopted the shared projection of that redesign.
The agent later extended the screening runs to save checkpoints, and an analysis of these checkpoints led to step 6.
After one misranking, the search corrected its procedure, and the corrected procedure chose the steps that led to the selected model.
Refinement also adapts the procedure to the difficulties of other tasks.
On DVS128 Gesture under the hard constraint, seven of the first 62 candidates exceeded the cap, and none of the last 38 did once the agent checked the SynOps of each training seed for all its changes.
Appendix~\ref{app:evidence} gives further examples from other searches.
Gains in the procedure thus become gains in the model, which is the recursion that RSI describes.

\paragraph{Recursive self-improvement improves the selected models.}
To isolate the role of recursive self-improvement, we ablate it on CIFAR10-DVS under both constraints.
A variant of \method keeps the archive but resets the procedure to $\Pi_0$ before each iteration.
Each refinement then lasts only one iteration, so the variant performs sighted search without recursive self-improvement.
Under both constraints, the models selected by \method score higher than those of the variant, as Appendix~\ref{app:ablation} reports.
The ablation thus confirms that recursive self-improvement adds to the gains of sighted search.
These results show that \method improves both the SNNs and how it designs them, as RSI requires.

\subsection{What \method designs}
\label{sec:designs}

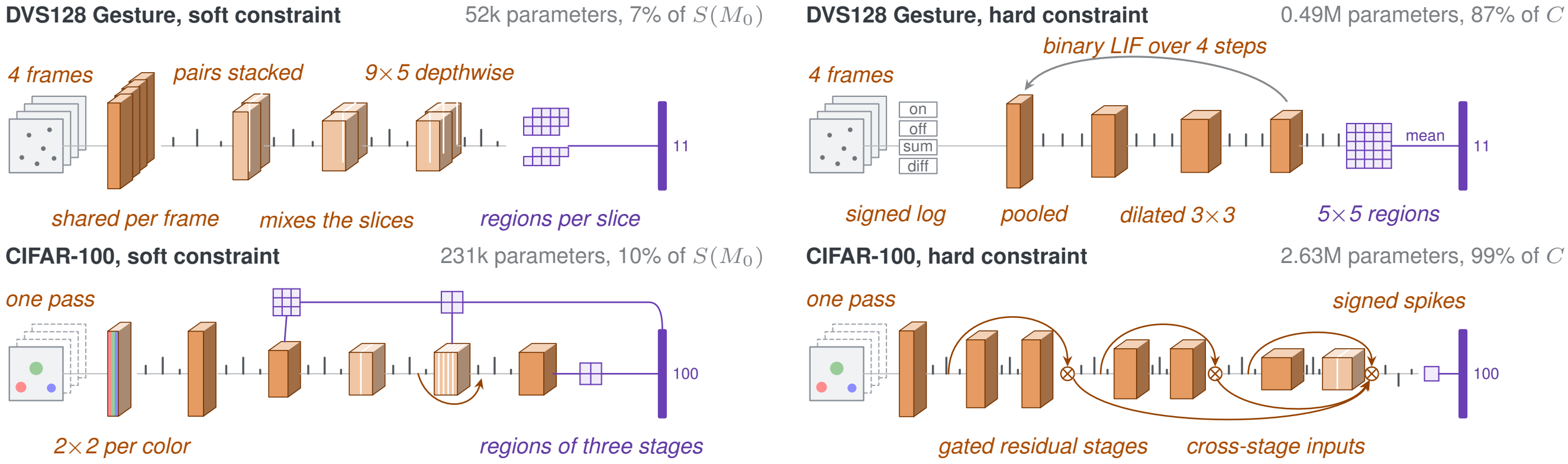
\begin{figure*}[t]
  \centering
  {\sffamily
\begin{tikzpicture}[line cap=round, line join=round, >={Stealth[length=3.4pt, width=3pt]}]
\tikzset{
  ttl/.style={anchor=west, font=\scriptsize\bfseries, text=cInk, inner sep=0pt},
  stat/.style={anchor=east, font=\scriptsize, text=cInk!65, inner sep=0pt},
  tag/.style={font=\scriptsize\itshape, text=cModel!80!black, inner sep=1pt, align=center},
  rtag/.style={tag, text=cSee!90!black},
  sml/.style={font=\tiny, text=cInk!75, inner sep=0.5pt},
}
\newcommand{\Ls}[6]{%
  \pgfmathsetmacro{\hh}{0.36+0.2*ln(#3/4)/ln(2)}%
  \pgfmathsetmacro{\ww}{0.08+0.045*ln(#4/8)/ln(2)}%
  \pgfmathtruncatemacro{\fc}{#5==1 ? 62 : 36}%
  \fill[cModel!\fc!white!45!white] (#1,#2+\hh/2) -- ++(0.14,0.1) -- ++(\ww,0) -- ++(-0.14,-0.1) -- cycle;
  \fill[cModel!\fc!white!70!black] (#1+\ww,#2-\hh/2) -- ++(0.14,0.1) -- ++(0,\hh) -- ++(-0.14,-0.1) -- cycle;
  \fill[cModel!\fc] (#1,#2-\hh/2) rectangle ++(\ww,\hh);
  \ifnum#5=1\else
    \pgfmathtruncatemacro{\gg}{#5==0 ? 5 : #5}\pgfmathtruncatemacro{\gm}{\gg-1}%
    \foreach \k in {1,...,\gm} \draw[white, line width=0.5pt] ({#1+\ww*\k/\gg},#2-\hh/2) -- ++(0,\hh) -- ++(0.14,0.1);
  \fi
  \draw[cModel!55!black, line width=0.3pt] (#1,#2-\hh/2) rectangle ++(\ww,\hh) (#1,#2+\hh/2) -- ++(0.14,0.1) -- ++(\ww,0) -- ++(0,-\hh) -- ++(-0.14,-0.1);
  \coordinate (#6-l) at (#1,#2); \coordinate (#6-r) at ({#1+\ww+0.07},#2);
  \coordinate (#6-t) at ({#1+\ww/2+0.07},{#2+\hh/2+0.1}); \coordinate (#6-b) at ({#1+\ww/2},{#2-\hh/2});}
\newcommand{\Sp}[4]{%
  \draw[cInk!35, line width=0.35pt] (#1,#3) -- (#2,#3);
  \foreach \k/\lv in {0/2, 1/4, 2/1} {
    \pgfmathsetmacro{\tx}{#1+(#2-#1)*(\k+0.5)/3}%
    \pgfmathsetmacro{\th}{#4==1 ? 0.045*\lv : 0.13}%
    \draw[cInk!85, line width=0.65pt] (\tx,#3) -- ++(0,\th);}}
\newcommand{\Sps}[3]{%
  \draw[cInk!35, line width=0.35pt] (#1,#3) -- (#2,#3);
  \foreach \k/\lv in {0/2, 1/-3, 2/1} {
    \pgfmathsetmacro{\tx}{#1+(#2-#1)*(\k+0.5)/3}%
    \draw[cInk!85, line width=0.65pt] (\tx,#3) -- ++(0,0.045*\lv);}}
\newcommand{\Gate}[1]{%
  \draw[cModel!70!black, line width=0.45pt, fill=white] #1 circle (0.075);
  \draw[cModel!70!black, line width=0.45pt] ($#1+(-0.045,-0.045)$) -- ($#1+(0.045,0.045)$) ($#1+(-0.045,0.045)$) -- ($#1+(0.045,-0.045)$);}
\newcommand{\Gr}[4]{%
  \begin{scope}[shift={#1}]
    \fill[cSeeF] ({-#3*#4/2},{-#2*#4/2}) rectangle ({#3*#4/2},{#2*#4/2});
    \foreach \i in {0,...,#3} \draw[cSee, line width=0.4pt] ({-#3*#4/2+\i*#4},{-#2*#4/2}) -- ++(0,{#2*#4});
    \foreach \j in {0,...,#2} \draw[cSee, line width=0.4pt] ({-#3*#4/2},{-#2*#4/2+\j*#4}) -- ++({#3*#4},0);
  \end{scope}}
\newcommand{\Fc}[2]{%
  \fill[cSee, rounded corners=0.6pt] ($#1+(-0.05,-0.5)$) rectangle ($#1+(0.05,0.5)$);
  \node[sml, anchor=west, text=cSee!90!black] at ($#1+(0.09,0)$) {#2};}
\newcommand{\Deck}[2]{%
  \foreach \k in {3,2,1} {
    \ifnum#2=0 \draw[cPrior!80, line width=0.4pt, dash pattern=on 1.2pt off 0.9pt, fill=white] ($#1+(0.085*\k,0.085*\k)$) rectangle ++(0.6,0.6);
    \else \draw[cPrior, line width=0.4pt, fill=cPriorF] ($#1+(0.085*\k,0.085*\k)$) rectangle ++(0.6,0.6); \fi}
  \draw[cPrior, line width=0.45pt, fill=cPriorF] #1 rectangle ++(0.6,0.6);
  \ifnum#2=0
    \fill[red!45] ($#1+(0.13,0.15)$) circle (0.06); \fill[green!50!black!40] ($#1+(0.3,0.36)$) circle (0.075); \fill[blue!45] ($#1+(0.47,0.14)$) circle (0.05);
  \else
    \foreach \x/\y in {0.14/0.17, 0.22/0.42, 0.38/0.27, 0.45/0.48, 0.31/0.1, 0.5/0.16} \fill[cInk!70] ($#1+(\x,\y)$) circle (0.026);
  \fi}

\begin{scope}[shift={(0,2.7)}]
\node[ttl] at (0,2.45) {DVS128 Gesture, soft constraint};
\node[stat] at (8.5,2.45) {52k parameters, 7\% of $S(M_0)$};
\def\yc{1.15}
\begin{scope}[yshift=-1.5mm]
\Deck{(0.05,0.85)}{1}
\node[tag] at (0.5,1.95) {4 frames};
\draw[cInk!35, line width=0.35pt] (0.65,\yc) -- (1.15,\yc);
\foreach \k in {3,2,1,0} {\Ls{1.15+0.08*\k}{\yc+0.08*\k}{32}{20}{1}{b1\k}}
\node[tag] at (1.45,0.32) {shared per frame};
\Sp{1.75}{2.55}{\yc}{1}
\foreach \k in {1,0} {\Ls{2.55+0.1*\k}{\yc+0.1*\k}{16}{32}{2}{b2\k}}
\node[tag] at (2.6,1.95) {pairs stacked};
\Sp{2.9}{3.55}{\yc}{1}
\foreach \k in {1,0} {\Ls{3.55+0.1*\k}{\yc+0.1*\k}{8}{128}{2}{b3\k}}
\node[tag] at (3.7,0.32) {mixes the slices};
\Sp{4.0}{4.6}{\yc}{1}
\foreach \k in {1,0} {\Ls{4.6+0.1*\k}{\yc+0.1*\k}{8}{128}{0}{b4\k}}
\node[tag] at (4.85,1.95) {9${\times}$5 depthwise};
\Sp{5.05}{5.6}{\yc}{1}
\foreach \k in {1,0} {
  \Gr{(6.0+0.1*\k,\yc+0.22+0.1*\k)}{2}{4}{0.1}
  \Gr{(6.0+0.1*\k,\yc-0.17+0.1*\k)}{1}{4}{0.1}}
\draw[cSee, line width=0.5pt] (6.3,\yc) -- (7.3,\yc);
\Fc{(7.35,\yc)}{11}
\node[rtag] at (6.2,0.32) {regions per slice};
\end{scope}
\end{scope}

\begin{scope}[shift={(8.95,2.7)}]
\node[ttl] at (0,2.45) {DVS128 Gesture, hard constraint};
\node[stat] at (8.5,2.45) {0.49M parameters, 87\% of $C$};
\def\yc{1.0}
\Deck{(0.05,0.7)}{1}
\node[tag] at (0.5,1.8) {4 frames};
\draw[cInk!35, line width=0.35pt] (0.65,\yc) -- (1.05,\yc);
\foreach \l [count=\i from 0] in {on, off, sum, diff} {
  \draw[cPrior, line width=0.4pt, fill=white] (1.05,{\yc+0.32-0.21*\i}) rectangle ++(0.42,0.17);
  \node[sml] at (1.26,{\yc+0.405-0.21*\i}) {\l};}
\node[tag] at (1.0,0.22) {signed log};
\draw[cInk!35, line width=0.35pt] (1.47,\yc) -- (2.25,\yc);
\Ls{2.25}{\yc}{30}{24}{1}{d1}
\node[tag] at (2.55,0.22) {pooled};
\Sp{2.55}{3.2}{\yc}{0}
\Ls{3.2}{\yc}{13}{128}{1}{d2}
\Sp{3.6}{4.2}{\yc}{0}
\Ls{4.2}{\yc}{9}{256}{1}{d3}
\Sp{4.65}{5.2}{\yc}{0}
\Ls{5.2}{\yc}{9}{64}{1}{d4}
\node[tag] at (4.15,0.22) {dilated 3${\times}$3};
\draw[->, cInk!60, line width=0.6pt] (5.38,1.5) to[out=125, in=55, looseness=0.6] (2.45,1.62);
\node[tag] at (3.9,2.1) {binary LIF over 4 steps};
\Sp{5.52}{6.05}{\yc}{0}
\Gr{(6.3,\yc)}{5}{5}{0.1}
\draw[cSee, line width=0.5pt] (6.55,\yc) -- (7.3,\yc);
\node[sml, text=cSee!90!black, anchor=south] at (6.93,\yc+0.03) {mean};
\Fc{(7.35,\yc)}{11}
\node[rtag] at (6.4,0.22) {5${\times}$5 regions};
\end{scope}

\begin{scope}[shift={(0,0)}]
\node[ttl] at (0,2.45) {CIFAR-100, soft constraint};
\node[stat] at (8.5,2.45) {231k parameters, 10\% of $S(M_0)$};
\def\yc{1.15}
\Deck{(0.05,0.85)}{0}
\node[tag] at (0.5,1.95) {one pass};
\draw[cInk!35, line width=0.35pt] (0.65,\yc) -- (1.15,\yc);
\pgfmathsetmacro{\hA}{0.36+0.2*ln(31/4)/ln(2)}
\foreach \c [count=\i from 0] in {red!45, green!50!black!40, blue!45} \fill[\c] ({1.15+0.04*\i},\yc-\hA/2) rectangle ++(0.04,\hA);
\fill[cModel!36!white!45!white] (1.15,\yc+\hA/2) -- ++(0.14,0.1) -- ++(0.12,0) -- ++(-0.14,-0.1) -- cycle;
\fill[cModel!36!white!70!black] (1.27,\yc-\hA/2) -- ++(0.14,0.1) -- ++(0,\hA) -- ++(-0.14,-0.1) -- cycle;
\draw[cModel!55!black, line width=0.3pt] (1.15,\yc-\hA/2) rectangle ++(0.12,\hA) (1.15,\yc+\hA/2) -- ++(0.14,0.1) -- ++(0.12,0) -- ++(0,-\hA) -- ++(-0.14,-0.1);
\node[tag] at (1.3,0.32) {2${\times}$2 per color};
\Sp{1.48}{2.05}{\yc}{1}
\Ls{2.05}{\yc}{31}{32}{1}{a2}
\Sp{2.38}{2.95}{\yc}{1}
\Ls{2.95}{\yc}{7}{64}{1}{a3}
\Sp{3.3}{3.85}{\yc}{1}
\Ls{3.85}{\yc}{6}{128}{2}{a4}
\Sp{4.25}{4.8}{\yc}{1}
\Ls{4.8}{\yc}{6}{128}{0}{a5}
\draw[->, cModel!70!black, line width=0.5pt] (4.62,\yc) to[out=-75, in=-105, looseness=1.5] (5.33,\yc-0.05);
\Sp{5.2}{5.75}{\yc}{1}
\Ls{5.75}{\yc}{6}{160}{1}{a6}
\Gr{(3.15,1.95)}{3}{3}{0.1}
\Gr{(5.0,1.95)}{2}{2}{0.12}
\Gr{(6.55,\yc)}{2}{2}{0.12}
\draw[cSee, line width=0.5pt] (a3-t) -- (3.15,1.8) (a5-t) -- (5.0,1.83);
\draw[cSee, line width=0.5pt] (3.3,1.95) -- (4.88,1.95) (5.12,1.95) -- (7.2,1.95) to[out=0, in=90] (7.35,1.65);
\draw[cSee, line width=0.5pt] (6.13,\yc) -- (6.43,\yc) (6.67,\yc) -- (7.3,\yc);
\Fc{(7.35,\yc)}{100}
\node[rtag] at (6.55,0.32) {regions of three stages};
\end{scope}

\begin{scope}[shift={(8.95,0)}]
\node[ttl] at (0,2.45) {CIFAR-100, hard constraint};
\node[stat] at (8.5,2.45) {2.63M parameters, 99\% of $C$};
\def\yc{1.15}
\Deck{(0.05,0.85)}{0}
\node[tag] at (0.5,1.95) {one pass};
\draw[cInk!35, line width=0.35pt] (0.65,\yc) -- (1.05,\yc);
\Ls{1.05}{\yc}{32}{28}{1}{h1}
\Sp{1.35}{1.8}{\yc}{1}
\Ls{1.8}{\yc}{16}{56}{1}{h2}
\Sp{2.15}{2.42}{\yc}{1}
\Ls{2.42}{\yc}{16}{56}{1}{h3}
\draw[->, cModel!70!black, line width=0.5pt] (1.6,\yc) .. controls (1.6,1.97) and (2.93,1.97) .. (2.93,\yc+0.08);
\Gate{(2.93,\yc)}
\Sp{3.01}{3.45}{\yc}{1}
\Ls{3.45}{\yc}{8}{112}{1}{h4}
\Sp{3.84}{4.08}{\yc}{1}
\Ls{4.08}{\yc}{8}{112}{1}{h5}
\draw[->, cModel!70!black, line width=0.5pt] (3.3,\yc) .. controls (3.3,1.86) and (4.58,1.86) .. (4.58,\yc+0.08);
\Gate{(4.58,\yc)}
\Sp{4.66}{5.1}{\yc}{1}
\Ls{5.1}{\yc}{4}{384}{1}{h6}
\Sp{5.57}{5.78}{\yc}{1}
\Ls{5.78}{\yc}{4}{384}{2}{h7}
\draw[->, cModel!70!black, line width=0.5pt] (4.95,\yc) .. controls (4.95,1.74) and (6.33,1.74) .. (6.33,\yc+0.08);
\draw[->, cModel!70!black, line width=0.5pt] (3.0,\yc-0.06) .. controls (3.3,0.5) and (6.0,0.5) .. (6.31,\yc-0.07);
\draw[->, cModel!70!black, line width=0.5pt] (4.6,\yc-0.06) .. controls (4.85,0.66) and (6.05,0.66) .. (6.3,\yc-0.075);
\Gate{(6.33,\yc)}
\Sps{6.41}{6.85}{\yc}
\node[tag] at (6.63,1.95) {signed spikes};
\Gr{(7.0,\yc)}{1}{1}{0.16}
\draw[cSee, line width=0.5pt] (7.08,\yc) -- (7.3,\yc);
\Fc{(7.35,\yc)}{100}
\node[tag] at (2.65,0.32) {gated residual stages};
\node[tag] at (5.25,0.32) {cross-stage inputs};
\end{scope}
\end{tikzpicture}}
  \caption{\textbf{Selected models on DVS128 Gesture and CIFAR-100 under both constraints.} Slabs are layers, with the height for the spatial size and the width for the channels, and white stripes mark grouped and depthwise convolutions. Ticks between layers are spikes. Their heights vary for graded spikes and are equal for binary spikes, and signed spikes point both up and down. Purple grids mark the regions that the readout uses, and labels name the main choices.}
  \label{fig:designs}
\end{figure*}
To examine the designs that spike-level reasoning finds and how they arise, we inspect the selected models.
\Cref{fig:designs} draws those on DVS128 Gesture and CIFAR-100 under both constraints, and Appendix~\ref{app:models} describes all eight.
For the same data, \method designs a different network for each constraint.
Under the soft constraint, the models have 52k and 231k parameters, respectively.
On DVS128 Gesture, a shared layer encodes each frame, and the outputs of consecutive frames are stacked into two slices, so the later layers run twice instead of four times.
The CIFAR-100 model convolves each color separately with $2{\times}2$ kernels in its first layer and averages regions of three stages in its readout.
The models for the hard constraint are larger, with 0.49M and 2.63M parameters, and spend most of the cap.
In the CIFAR-100 model, gates scale the input to the neurons of each residual stage, the earlier stages also feed the last one, and the neurons of the last stage emit signed spikes.

The redesign that produced the selected model on DVS128 Gesture under the hard constraint shows how such a choice arises.
In the parent, the first convolution spent about half of the SynOps according to the per-layer statistics, and part of its input was a smoothed copy of the events.
The agent replaced this copy with the sum and difference of the two polarities, which are nonzero only where events occur and cost fewer SynOps.
Together with a wider middle layer, this change added 1.9 points of validation accuracy with fewer SynOps than the parent.

Most of these choices concern the input, the time steps, the spikes, and the readout, which lie outside the layer stack that architecture search usually varies.
\method therefore designs complete SNNs rather than layer stacks.
From the input encoding to the readout, spike-level reasoning tailors each network to its objective and data, including parts that a predefined space leaves fixed.

\subsection{Generality across trade-offs and initial models}
\label{sec:generality}

\begin{table}[t]
  \centering
  \caption{\textbf{Trade-offs on CIFAR10-DVS.} Test results of the models selected from the spiking LeNet under exponents $w$, which are also given as multiples of the exponent $w_0=-0.07$ of the soft constraint. The spiking LeNet has a test accuracy $A_0$ of 61.00\%, and $S$ is relative to its SynOps.}
  \label{tab:tradeoff}
  \small
  \setlength{\tabcolsep}{3.2pt}
  \begin{tabular}{@{}lcccccc@{}}
\toprule
$w$ & $-0.0175$ & $-0.035$ & $-0.0525$ & $-0.07$ & $-0.105$ & $-0.14$ \\
$w/w_0$ & 0.25 & 0.5 & 0.75 & 1 & 1.5 & 2 \\
\midrule
$R$ & 66.10 & 66.03 & 71.84 & 72.23 & 82.19 & 85.31 \\
$A$ (\%) & 64.50 & 64.47 & 64.80 & 59.57 & 60.23 & 59.83 \\
$S$ (\%) & 25 & 51 & 14 & 6 & 5 & 8 \\
\bottomrule
\end{tabular}

\end{table}
\begin{table}[t]
  \centering
  \caption{\textbf{Initial models on CIFAR10-DVS.} Test results of the models selected from each initial model, whose test accuracy is $A_0$. $S$ is relative to the initial model under the soft constraint and to the cap under the hard constraint.}
  \label{tab:initial}
  \small
  \setlength{\tabcolsep}{2.2pt}
  \begin{tabular}{@{}lccccc@{}}
\toprule
\multirow{2}{*}{Initial model} & \multirow{2}{*}{$A_0$ (\%)} & \multicolumn{2}{c}{Soft constraint} & \multicolumn{2}{c}{Hard constraint} \\
\cmidrule(lr){3-4}\cmidrule(lr){5-6}
 & & $R\,\uparrow$ & $S$ (\%) & $A$ (\%) $\uparrow$ & $S$ (\%) \\
\midrule
Spiking LeNet & 61.00 & 72.23 & 6 & 67.50 & 93 \\
SEW-ResNet-18~\cite{sew2021} & 63.17 & 69.17 & 18 & 68.50 & 85 \\
MS-ResNet-18~\cite{msresnet2024} & 60.70 & 71.59 & 13 & 64.97 & 91 \\
SpikingResformer~\cite{spikingresformer2024} & 63.50 & 77.14 & 6 & 68.03 & 52 \\
Meta-SpikeFormer~\cite{sdtv22024} & 62.53 & 74.88 & 8 & 74.60 & 81 \\
\bottomrule
\end{tabular}

\end{table}
On CIFAR10-DVS, we further ask whether the selected models follow the trade-off that a task sets and whether \method improves larger SNNs of other architectures.
\paragraph{Trade-offs.}
We also run the search under five other exponents $w$.
They range from a quarter of the exponent $w_0=-0.07$ of the soft constraint to twice that value.
In \cref{tab:tradeoff}, the selected models shift from gaining accuracy to saving SynOps as SynOps gain weight in the score.
Up to three quarters of $w_0$, they are 3.5 to 3.8 points more accurate than the initial model with 14\% to 51\% of its SynOps.
From $w_0$ on, they need 5\% to 8\% of the SynOps.
The score ranks the candidates under each exponent, and the agent predicts the effect of each change on both objectives, so the search follows the trade-off.
Whether a task favors accuracy or low cost, \method adapts autonomously to its priorities and returns an SNN designed for them.

\paragraph{Initial models.}
We also start from four SNNs of the SOUL toolkit with 6M to 11M parameters.
They are the residual SEW-ResNet-18~\cite{sew2021} and MS-ResNet-18~\cite{msresnet2024} and the spiking transformers SpikingResformer~\cite{spikingresformer2024} and Meta-SpikeFormer~\cite{sdtv22024}.
According to \cref{tab:initial}, \method improves the accuracy of each initial model by 4.3 to 12.1 points under the hard constraint.
Under the soft constraint, the selected models score 6.0 to 13.6 higher than the initial models.
From a small LeNet to residual networks and transformers with 6M to 11M parameters, \method improves SNNs of different sizes and architectures.

\section{Conclusion}
\label{sec:conclusion}

LLM-driven program search can write new code for SNNs, yet a fixed algorithm runs its search.
We presented \method, which applies recursive self-improvement to SNN design.
It performs a sighted search over complete model programs by spike-level reasoning, improves its procedure along with the models, and pursues resource-aware objectives.
On four datasets, \method outperforms three LLM-driven program search methods under both soft and hard constraints on SynOps, and recursive self-improvement contributes to these gains.
On CIFAR10-DVS, it also follows changes in the trade-off and improves larger initial models.
We see this as a step toward research loops that tailor SNNs to each deployment and improve their procedure along the way.

\section*{LLM Usage Statement}
We used Claude Code, an LLM-based coding assistant, to write code for the experiments and analyses, to search for related work, and to draft and edit the paper.
We reviewed and tested the code, checked the cited papers and the manuscript for accuracy, and take full responsibility for the content of the paper.

{
    \small
    \bibliographystyle{ieeenat_fullname}
    \bibliography{references}
}

\clearpage
\setcounter{page}{1}
\renewcommand{\thepage}{S\arabic{page}}
\maketitlesupplementary
\appendix

\section{Implementation details}
\label{app:impl}
\suppressfloats[t]

\paragraph{Datasets.}
DVS128 Gesture and CIFAR10-DVS are event-based, and CIFAR-10 and CIFAR-100 contain static images.
\Cref{tab:supp-data} lists their inputs and the sizes of their training, validation, and test splits.

\begin{table}[t]
  \centering
  \caption{\textbf{Datasets, recipes, and initial models.} Input shape per time step, split sizes, the training recipe, and the initial model with its validation results and cap $C$. SynOps are per sample.}
  \label{tab:supp-data}
  \scriptsize
  \setlength{\tabcolsep}{2.6pt}
  \begin{tabular}{@{}lcccc@{}}
    \toprule
    & DVS128 & CIFAR10- & CIFAR-10 & CIFAR-100 \\
    & Gesture & DVS & & \\
    \midrule
    Classes & 11 & 10 & 10 & 100 \\
    Input & $2{\times}64{\times}64$ & $2{\times}48{\times}48$ & $3{\times}32{\times}32$ & $3{\times}32{\times}32$ \\
    Train / val. / test & 719 / 457 / 288 & 8k / 1k / 1k & 45k / 5k / 10k & 45k / 5k / 10k \\
    Batch size & 64 & 256 & 256 & 256 \\
    Learning rate & $5\times10^{-4}$ & $10^{-3}$ & $4\times10^{-3}$ & $4\times10^{-3}$ \\
    Weight decay & $10^{-2}$ & 0 & 0 & 0 \\
    \midrule
    Parameters & 4.19M & 1.44M & 0.26M & 0.31M \\
    Val.\ accuracy (\%) & 80.26 & 62.07 & 79.92 & 47.07 \\
    Val.\ SynOps ($10^7$) & 1.26 & 1.43 & 1.07 & 1.13 \\
    Cap $C$ ($10^7$) & 1.3 & 1.5 & 1.1 & 1.2 \\
    \bottomrule
  \end{tabular}
\end{table}

\paragraph{Training and evaluation.}
The evaluator trains each candidate from scratch for 100 epochs with Adam, a cosine learning-rate schedule, and the cross-entropy loss.
Training uses the data augmentation of the SOUL toolkit~\cite{soul2025}.
\Cref{tab:supp-data} lists the batch sizes, learning rates, and weight decays.
Under the hard constraint, $S(M)\le C$ in \cref{eq:objective} must hold for each training seed.

\paragraph{Initial models.}
The spiking LeNet has three $5{\times}5$ convolutions with 32, 64, and 96 channels and LIF neurons.
A linear layer of 512 LIF neurons reads the flattened output of the last convolution, and the readout uses their spike counts averaged over time.
The number of parameters thus depends on the input size and the number of classes.
For the spiking transformers of \cref{sec:generality}, the SynOps also include the products of two activations in attention.

\section{Baselines}
\label{app:baselines}

We run EoH~\cite{eoh2024} and FunSearch~\cite{funsearch2024} with LLM4AD~\cite{llm4ad2024} and run OpenArchEvo~\cite{openarchevo2026} with its released code, adding the prompts, the initial program, and the evaluation.
The prompts contain the task description, the spiking constraints, and the counting rule.
They also give the input spike rate and SynOps of each layer of the initial model.
The fitness of a program is its validation score $R$.
Each method returns its highest-scoring program.

\paragraph{EoH and FunSearch.}
Both use the default settings of LLM4AD with the number of samples set to the budget.

\paragraph{OpenArchEvo.}
The search algorithm runs as released, with its scale set to the budget.
The program is the complete model instead of one block of a sequence model.

\begin{table}[t]
  \centering
  \caption{\textbf{LLM usage per search.} Range over the eight settings, in millions of tokens. Cached input counts the input tokens served from the prompt cache of the API, and uncached input counts the rest. The last column counts the iterations of \method and the LLM calls of the baselines.}
  \label{tab:supp-resources}
  \small
  \setlength{\tabcolsep}{3.4pt}
  \begin{tabular}{@{}lcccc@{}}
\toprule
\multirow{2}{*}{Method} & Uncached & Cached & \multirow{2}{*}{Output} & Iterations \\
 & input & input & & or calls \\
\midrule
EoH & 0.53--0.95 & 0.23--0.60 & 0.21--0.33 & 101--214 \\
FunSearch & 0.51--0.89 & 0.27--0.64 & 0.28--0.51 & 108--201 \\
OpenArchEvo & 10--12 & 5.8--6.4 & 7.1--8.4 & 1{,}008--1{,}033 \\
\method & 3.0--7.8 & 294--1{,}052 & 0.97--2.3 & 20--50 \\
\bottomrule
\end{tabular}

\end{table}

\begin{figure*}[t]
  \centering
  \begin{tikzpicture}[font=\scriptsize]
\begin{groupplot}[
  group style={group size=4 by 2, horizontal sep=0.95cm, vertical sep=1.05cm},
  width=4.75cm, height=3.7cm,
  xmin=0, xmax=100,
  xtick={0,50,100},
  axis line style={draw=black!60, line width=0.5pt},
  tick style={draw=black!60}, tick align=outside, major tick length=2pt, minor tick length=0pt,
  axis x line*=bottom, axis y line*=left,
  ymajorgrids, grid style={draw=black!8, line width=0.4pt},
  unbounded coords=discard, filter discard warning=false,
  title style={font=\scriptsize\bfseries, yshift=-4pt},
]
\newcommand{\searchcurves}[2]{%
  \addplot[const plot, draw=cFun, line width=0.8pt, dash pattern=on 4pt off 1.5pt] table[x=k, y=best]{figures/plotdata/best_#1_#2_funsearch.dat};
  \addplot[const plot, draw=cEoH, line width=0.8pt, dash pattern=on 1.2pt off 1.2pt] table[x=k, y=best]{figures/plotdata/best_#1_#2_eoh.dat};
  \addplot[const plot, draw=cOAE, line width=0.8pt, dash pattern=on 4pt off 1.5pt on 1pt off 1.5pt] table[x=k, y=best]{figures/plotdata/best_#1_#2_openarchevo.dat};
  \addplot[const plot, draw=cOurs, line width=1.4pt] table[x=k, y=best]{figures/plotdata/best_#1_#2_ours.dat};
}
\nextgroupplot[title={DVS128 Gesture}, ylabel={Accuracy $A$ (\%)}, legend to name=allsearchlegend, legend columns=4,
               legend style={draw=none, font=\scriptsize, /tikz/every even column/.append style={column sep=8pt}}]
  \searchcurves{dvsgesture}{hard}
  \legend{FunSearch, EoH, OpenArchEvo, \method}
\nextgroupplot[title={CIFAR10-DVS}]
  \searchcurves{cifar10dvs}{hard}
\nextgroupplot[title={CIFAR-10}]
  \searchcurves{cifar10}{hard}
\nextgroupplot[title={CIFAR-100}]
  \searchcurves{cifar100}{hard}
\nextgroupplot[ylabel={Score $R$}, xlabel={Trained candidates}]
  \searchcurves{dvsgesture}{soft}
\nextgroupplot[xlabel={Trained candidates}]
  \searchcurves{cifar10dvs}{soft}
\nextgroupplot[xlabel={Trained candidates}]
  \searchcurves{cifar10}{soft}
\nextgroupplot[xlabel={Trained candidates}]
  \searchcurves{cifar100}{soft}
\end{groupplot}
\node[anchor=south] at ($(group c2r1.north)!0.5!(group c3r1.north)+(0,0.42)$) {\pgfplotslegendfromname{allsearchlegend}};
\end{tikzpicture}
  \caption{\textbf{Search progress in all settings.} Best validation result of each method against the number of trained candidates. The top row shows the accuracy within the cap under the hard constraint, and the bottom row shows the score $R$ under the soft constraint.}
  \label{fig:allsearch}
\end{figure*}
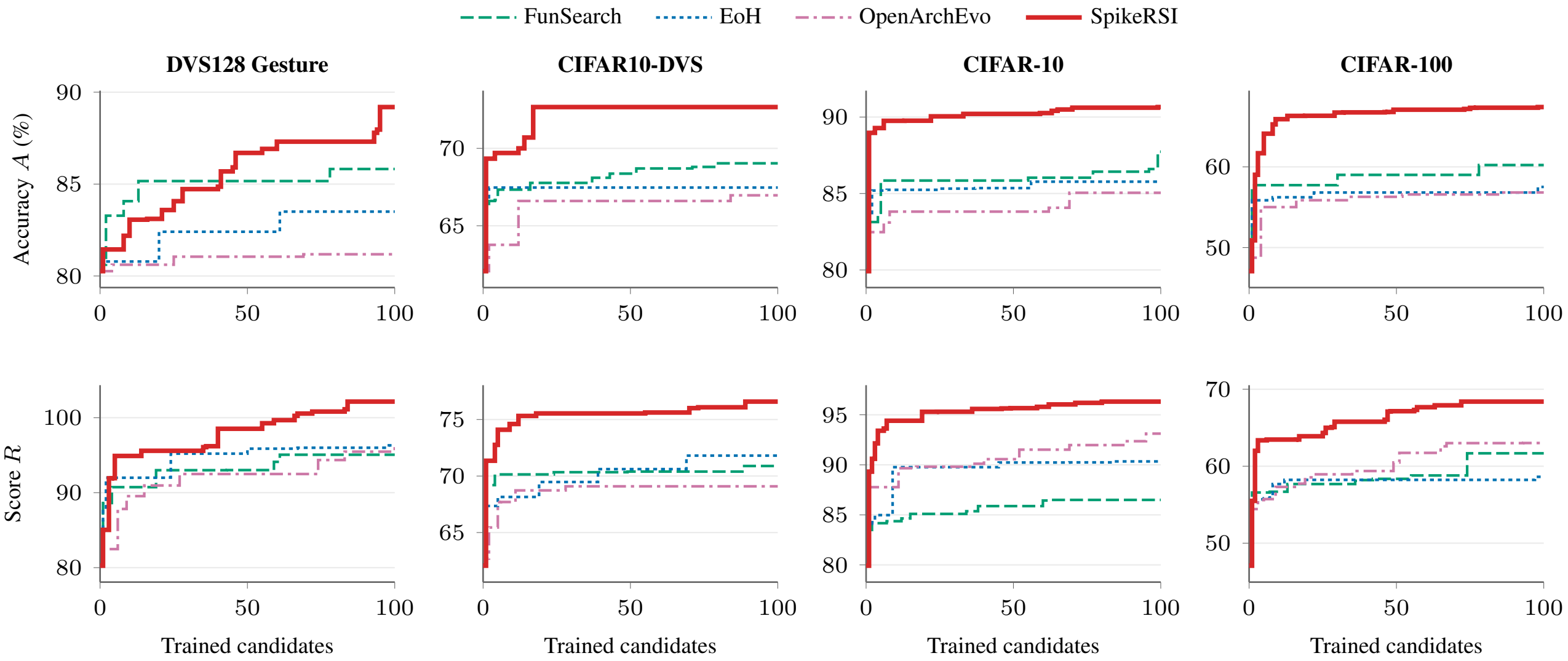

\section{LLM usage}
\label{app:resources}

\Cref{tab:supp-resources} lists the usage of the LLM.

\begin{table*}[t]
  \centering
  \caption{\textbf{Steps on the path of \cref{fig:case}.} The observation that the agent cited, the change, and the validation score $R$.}
  \label{tab:supp-case}
  \small
  \setlength{\tabcolsep}{0pt}
  \begin{tabular}{@{}c@{\hspace{6pt}}p{0.52\textwidth}@{\hspace{10pt}}p{0.36\textwidth}@{\hspace{8pt}}r@{}}
    \toprule
    & Observation cited by the agent & Change & $R$ \\
    \midrule
    \casestep{1} & The four time steps repeat the image, and the first convolution spends 67\% of the SynOps on the four copies. & Graded spikes, each layer computed once & 55.5 \\
    \casestep{2} & The second convolution carries 56\% of the SynOps at an input spike rate of 49\%. & Threshold shift that sparsifies its input & 60.4 \\
    \casestep{3} & A shared projection improved generalization in the redesign of \cref{fig:overview}. & Shared $1{\times}1$ projection and spike-average readout & 65.0 \\
    \casestep{4} & The first layer and the late convolution spend 31\% and 29\% of the SynOps. & Smaller first layer and depthwise residual branch & 65.8 \\
    \casestep{5} & Early features reach the readout only through one projection. & Readout from three stages & 67.1 \\
    \casestep{6} & Saved checkpoints of screening runs showed that max pooling roughly doubles early activity. & Strided convolution instead of pooling & 67.7 \\
    \casestep{7} & A pointwise first layer lost 7.3 points in a screening run. & Filters grouped by color, then mixed & 67.9 \\
    \casestep{8} & A wider filter bank gained 1.3 points over an unchanged control in a screening run. & Wider filter bank, the selected model & 68.4 \\
    \bottomrule
  \end{tabular}
\end{table*}

\section{Dynamics of recursive self-improvement}
\label{app:rsi}

\subsection{Search progress in all settings}
\label{app:search}

\Cref{fig:allsearch} extends the right panel of \cref{fig:case} to all eight settings.

\subsection{Steps of the case study}
\label{app:case}

\Cref{tab:supp-case} lists the numbered steps of \cref{fig:case}, each with the observation that the agent cited in the proposal of that step.

\begin{table*}[t]
  \centering
  \caption{\textbf{Ablation of recursive self-improvement on CIFAR10-DVS.} Test results of the models that \method and a variant select, averaged over the training seeds. The variant keeps the archive but resets the procedure to $\Pi_0$ before each iteration. $S$ is relative to the cap under the hard constraint and to the initial model under the soft constraint. Bold marks the better $A$ under the hard constraint and the better $R$ under the soft constraint.}
  \label{tab:ablation}
  \small
  \begin{tabular}{lccccc}
    \toprule
    \multirow{2}{*}{Method} & \multicolumn{2}{c}{Hard constraint} & \multicolumn{3}{c}{Soft constraint} \\
    \cmidrule(lr){2-3}\cmidrule(lr){4-6}
     & $A$ (\%) $\uparrow$ & $S$ (\%) & $R\,\uparrow$ & $A$ (\%) & $S$ (\%) \\
    \midrule
    Reset to $\Pi_0$ & 65.93 & 98 & 70.52 & 62.40 & 17 \\
    \oursrow \method & \textbf{67.50} & 93 & \textbf{72.23} & 59.57 & 6 \\
    \shadedbottomrule
  \end{tabular}
\end{table*}

\begin{table*}[t]
  \centering
  \caption{\textbf{Models selected by \method.} Parameters, test SynOps $S$ relative to the cap under the hard constraint and to the initial model under the soft constraint, and design.}
  \label{tab:supp-models}
  \small
  \setlength{\tabcolsep}{4pt}
  \begin{tabular}{@{}llrrp{11.1cm}@{}}
    \toprule
    Dataset & Constraint & Params & $S$ (\%) & Design \\
    \midrule
    DVS128 Gesture & Hard & 0.49M & 87 & Four time steps. Polarities with their sum and difference under a signed logarithm as input, four dilated $3{\times}3$ convolutions, and a $5{\times}5$ grid readout. \\
    CIFAR10-DVS & Hard & 0.93M & 93 & One pass over the averaged frames. Seven convolutional layers with parallel $3{\times}3$ and $5{\times}5$ branches in the penultimate stage. \\
    CIFAR-10 & Hard & 1.87M & 97 & One pass. Seven $3{\times}3$ convolutional layers, two with depthwise side branches, and a readout of four gated fully connected layers on overlapping regions of three stages. \\
    CIFAR-100 & Hard & 2.63M & 99 & One pass. Gated residual stages with cross-stage inputs and signed spikes in the last stage. \\
    \midrule
    DVS128 Gesture & Soft & 52k & 7 & A shared layer for each frame, with the outputs of consecutive frames stacked into two slices. Grouped and depthwise convolutions and a readout over regions of each slice. \\
    CIFAR10-DVS & Soft & 95k & 6 & One pass over the averaged frames. Grouped $3{\times}3$ and $1{\times}1$ convolutions, a weight-free pooling branch, and a grouped residual block with dilation. \\
    CIFAR-10 & Soft & 78k & 13 & One pass. A $2{\times}2$ first layer, six blocks of depthwise or grouped $3{\times}3$ convolutions with $1{\times}1$ mixing, and a readout that averages three stages. \\
    CIFAR-100 & Soft & 231k & 10 & One pass. A $2{\times}2$ first layer grouped by color, a strided $3{\times}3$ and a grouped $2{\times}2$ convolution, a $1{\times}1$ projection, and a readout that averages three stages. \\
    \bottomrule
  \end{tabular}
\end{table*}

\subsection{Refinements of the procedure}
\label{app:evidence}

The excerpts below show how the agent refined its screening runs, cap checks, design rules, and tools in several searches, and how later iterations followed these refinements.

\paragraph{Screening protocol.}
On DVS128 Gesture under the hard constraint, a short screening run on one fold ranked a redesign 6.8 points above its parent, and full training reversed the order.
In the second iteration, the agent wrote: ``Screen the next redesign with more than one person-held-out training fold or training seed and a longer shortened schedule \dots''
From the next iteration on, it screened each variant on more folds and for more epochs.
On DVS128 Gesture under the soft constraint, a screening run whose average accuracy did not hold in full training led the agent to revise its screening in the eighth iteration.
It wrote: ``Future screens should use final candidate constructors, repeated paired optimization seeds, longer shortened schedules and additional people, rather than elevate a single mean score.''
It rewrote its screening code for the next iteration, and the later redesigns on the path to the selected model were chosen with the new screening runs.

\paragraph{Cap checks.}
On DVS128 Gesture under the hard constraint, a redesign whose mean SynOps lay below the cap exceeded it with one training seed.
In the tenth iteration, the agent recorded that ``below-cap average operations do not establish zero averaged excess,'' and from then on it scaled the SynOps of its screening runs to the most expensive training seed of the parent.
Seven of the first 62 candidates exceeded the cap, and once the agent applied this check to all its changes, none of the last 38 did.
On CIFAR-10 under the hard constraint, the agent inspected the SynOps of each training seed in the fourteenth iteration and found that ``the positive-part excess is computed per seed before averaging, so a below-ceiling mean does not guarantee zero excess.''
It added a margin for each seed to its screening runs and tightened the margin after two further candidates exceeded the cap, and none of the last 56 candidates did.
In the thirtieth iteration, the margin excluded the design that ranked second in the screening runs, and the third-ranked design, which the agent promoted instead, is an ancestor of the selected model.

\paragraph{Design rules.}
On CIFAR-10 under the hard constraint, the agent recorded in the twenty-fourth iteration: ``Full-channel grouped/shuffled middle replacement has not recovered the parent's accuracy and should not be repeated as another width/group neighbor.''
None of the 52 later candidates used grouped convolutions in its main path, and the selected model keeps a dense main path with depthwise side branches.

\paragraph{Tools.}
On CIFAR10-DVS under the soft constraint, two candidates turned out to be equivalent, and the agent noted that ``this duplicate family consumed two candidate units and must be canonicalized in future screens.''
It wrote a check for functionally equivalent candidates and applied it in the following iterations.

\subsection{Ablation of recursive self-improvement}
\label{app:ablation}

To isolate the effect of recursive self-improvement, we run the searches on CIFAR10-DVS under both constraints with a variant of \method.
Before each iteration, the variant keeps the archive with its candidates and their validation results but resets the procedure to $\Pi_0$.
The reset removes the screening runs and analyses of earlier iterations with their results, together with the design rules and the plans.
The variant thus performs the sighted search of \cref{sec:sighted} without recursive self-improvement.
All other settings are those of \cref{sec:setup}.

In \cref{tab:ablation}, the model selected by \method under the hard constraint reaches a test accuracy of 67.50\%, against 65.93\% for the variant.
Under the soft constraint, \method selects a model that scores 72.23 with 6\% of the SynOps of the initial model.
For the variant, these values are 70.52 and 17\%.

In \method, later iterations inherit each refinement.
The check for functionally equivalent candidates described in Appendix~\ref{app:evidence}, for instance, served the following iterations of the search under the soft constraint.
In the variant, such a check applies only within the iteration in which the agent adds it.
Under both constraints, inheriting the refinements leads to higher-scoring SNNs than restarting from $\Pi_0$.

With recursive self-improvement, \method accumulates the refinements of its procedure across iterations and turns them into better SNNs.
As the procedure improves, so do the SNNs it produces.

\section{Selected models}
\label{app:models}

\Cref{tab:supp-models} describes the eight models selected by \method.

\FloatBarrier
\section{The initial procedure\texorpdfstring{\protect\newline}{} and the task description}
\label{app:texts}
This section presents the skill that gives the agent its initial procedure, the spiking constraints that the evaluator checks, and the objectives in the task description for CIFAR-100.

\begin{textcard}{SKILL.md \quad initial procedure}{txt:skill}
\cardheading{Optimize SNN models}
Act as the optimizer of the spiking neural network (SNN) model in the supplied workspace. The data, the training recipe and the evaluation are fixed; a node is a complete model folder, including its neuron code. The goal is models that beat the seed on the objectives in \code{context.json}.\par
Read this skill's references before applying them. The \emph{workspace guide} defines nodes, the archive, the candidate budget, and decisions. The \emph{evaluation interface} defines \code{evaluate} and its results. The \emph{model contract} defines what a model must satisfy and how its synaptic operations are counted. The workspace's \code{task\char`\_\allowbreak{}card.md} describes the task and the seed model.\par
\cardheading{Complete one iteration}
\begin{cardenum}
\item \textbf{Inspect the archive.} Inspect the archive for the active iteration and its parent, the previous decisions, the nodes that beat the seed, the front, prior outcomes, and the remaining candidate budget.
\item \textbf{Diagnose the parent.} Read the parent's model folder and training results, and those of its children from earlier iterations. Complete the \emph{diagnostic procedure}, then form falsifiable improvement hypotheses.
\item \textbf{Create candidates.} Create the candidates this iteration needs within the remaining budget, each a copy of the parent's model folder that tests one hypothesis. A hypothesis can be a single change, a combination of changes that earlier results support, or a redesign: a model rebuilt around a different architecture, such as other depths, widths, kernels, downsampling, connections, neurons, processing across time steps or head, drawing on the diagnosis, the \emph{design techniques} and other established spiking network designs. Include at least one redesign in every iteration, the most valuable model you can build for the objectives from all the evidence so far, keeping parts of the parent only where the evidence supports them, so that the search also explores beyond small changes to the parent. Screen each redesign before creating its candidate: in a scratch folder, train it and a few variants for a shortened schedule on part of the training split, compare them on the objectives over the held-out rest, split by group like the validation split, and create the candidate from the best variant. Aim each candidate at an effect beyond the objectives' tolerances, since a smaller effect cannot be told apart from noise. Change any file of the copy, including the neuron and surrogate gradient code. Write \code{proposal.json} in each candidate folder with the supporting observation, change, predicted effect, and falsifying outcome.
\item \textbf{Evaluate candidates.} Evaluate ready candidates in parallel with \code{evaluate}, one call per candidate, and wait until every call has returned. Read each completed evaluation and the candidate's training results; for an invalid or failed candidate, read its violations or error.
\item \textbf{Select and return.} Refresh the archive. Compare the parent, the candidates, and the history, then select the next parent: usually a node on the front, or another node when the evidence shows its line of changes can still beat the seed. Across iterations, take parents from different parts of the front, including its best node on each objective, so that the whole front improves. Choose \code{stop} when the budget is used up or when you judge that further candidates will not extend the front. Write the active iteration's decision, then return.
\end{cardenum}
\cardheading{Diagnose the parent model}
Analyze the parent's training results to decide how to change its model. Start with \code{training.md}, and follow into \code{training.json} and the model code as needed. Expand your reading when the evidence is incomplete or conflicting.\par
\begin{cardenum}
\item \textbf{Locate the operations.} In the per-layer table, find which layers carry the synaptic operations, with their input nonzero rates and their split into accumulates and multiply-accumulates, and relate them to the code that produces them, including how many time steps each layer processes. From the model contract's counting rules and input limits, work out how each layer could carry the same information with fewer counted operations.
\item \textbf{Read the fit.} The training curves show whether the model converges under the fixed recipe. Per-class accuracy and the confusion matrix show which classes it fails to fit. These come from the training split: they show fit, not generalization.
\item \textbf{Learn from earlier children.} For each earlier child of the parent, compare its change, prediction, and validation outcome with the parent's, and note which hypotheses failed.
\item \textbf{Check open questions on the training split.} When the results above cannot settle a question that a hypothesis depends on, analyze the training data in \code{data/\allowbreak{}train.pt} or the saved weights, or run a short training experiment on the training split, before spending a candidate on it.
\item \textbf{Identify improvements.} Link the observed limitations, where accuracy is lost or operations are spent, to model changes, from single changes to redesigns, preserving what worked.
\end{cardenum}
\cardheading{Apply design techniques}
These techniques from recent spiking network work often raise accuracy per counted operation. Try each one whose condition holds in a redesign or one of its screened variants, until the results of this run reject it.\par
\begin{carditem}
\item \textbf{Integer spikes.} The model contract counts each product once, whatever the integer value of its input, so neurons that emit integer levels up to \code{limits.spike\char`\_\allowbreak{}max\char`\_\allowbreak{}level} carry more information per counted operation than binary spikes. A neuron can quantize its drive into levels with a surrogate gradient, or emit the count of its binary spikes over the time steps; an integrate-and-fire neuron that receives its drive spread evenly over the steps, starts at half its threshold and resets by subtraction emits counts close to a rounded, clipped ReLU of the drive, so the network trains like a quantized one. Add residual branches before such a neuron rather than after it, so that the next layer still receives levels within the limit. When the time steps carry the same input, as when a static input repeats over the steps, compute the first layer once and run each hidden layer once on the levels instead of once per step.
\item \textbf{Separable convolutions.} When full spatial convolutions carry most of the operations, grouped or depthwise spatial convolutions followed by pointwise channel mixing produce each output with fewer products, and the saved operations can pay for depth, width or resolution.
\end{carditem}
\cardheading{Interpret results}
\begin{carditem}
\item \textbf{Objectives.} \code{context.json} lists each objective with its direction and tolerance, and the task card defines them. Each value is the final models' validation score, averaged over the search seeds. Validation results come only as these aggregates.
\item \textbf{Ties.} Differences within an objective's tolerance are ties; do not read them as progress.
\item \textbf{Beating the seed and the front.} A node beats the seed when it is at least as good as the seed on every objective and better on at least one, beyond the tolerances. The front holds the nodes that beat the seed and that no other such node outperforms, meaning matches or exceeds on every objective and exceeds on at least one, compared without tolerances; while no node beats the seed, the front is the seed alone.
\end{carditem}

\end{textcard}

\begin{textcard}{model\_contract.md \quad spiking constraints}{txt:contract}
\cardheading{Model contract}
\cardheading{Interface}
A model folder is the complete model: \code{model.py} plus any helper \code{.py} files, which \code{model.py} imports by module name. \code{model.py} defines:\par
\begin{cardcode}
def build_model(num_classes: int, time_steps: int, input_shape: tuple[int, ...]) -> torch.nn.Module
\end{cardcode}
\begin{carditem}
\item \textbf{Arguments.} The evaluator passes the values from \code{context.json} under \code{model\char`\_\allowbreak{}interface}.
\item \textbf{Input.} The model receives \code{x} shaped \code{[T, B, *input\char`\_\allowbreak{}shape]}. This tensor may be non-contiguous, so use \code{reshape} or \code{flatten} rather than \code{view} on it.
\item \textbf{Output.} The model returns logits shaped \code{[B, num\char`\_\allowbreak{}classes]}.
\item \textbf{Neuron state.} Before every forward pass, the evaluator calls \code{reset()} on every submodule that has one. Any state that carries across time steps must be cleared by a \code{reset()} method.
\item \textbf{Saved weights.} After training, the evaluator saves the model's \code{state\char`\_\allowbreak{}dict} and scores a freshly built model loaded with it, strictly, as the final test does. Everything the model learns or adapts during training must therefore be a parameter or a buffer, and state whose shape follows the batch, such as membrane potentials, must not be a persistent buffer.
\item \textbf{Training.} The evaluator trains the model from scratch with the fixed recipe in \code{context.json}, minimizing the cross-entropy between the returned logits and the labels. The evaluator fixes the data, loss, optimizer, schedule, epochs, batch size and augmentation; the model must not change any of them.
\item \textbf{Libraries.} Import only torch, the standard library and the folder's own modules. Do not read files, download anything or load pretrained weights.
\end{carditem}
\cardheading{Checks}
A candidate that breaks any of these rules is marked \code{invalid}:\par
\begin{carditem}
\item \textbf{Weights in Conv/Linear only.} Every parameter with two or more dimensions larger than 1 belongs to an \code{nn.Conv1d}, \code{nn.Conv2d}, \code{nn.Conv3d} or \code{nn.Linear}. These layers are where synaptic operations are counted. Per-channel parameters shaped like \code{[1, C, 1, 1]} are allowed anywhere.
\item \textbf{Spikes between layers.} Order the weight layers by when they first run in a forward pass. Every layer except the first and the last must receive integers no larger than \code{limits.spike\char`\_\allowbreak{}max\char`\_\allowbreak{}level} in magnitude. These are binary or ternary spikes, or a few spike tensors added together, as in SEW-style residuals.
\begin{carditem}
\item Exempt: the first layer reads the raw input.
\item Passes: max-pooling spikes.
\item Fails: average-pooling spikes, BatchNorm, scaling or any real-valued operation placed between a spiking neuron and the next weight layer.
\end{carditem}
\item \textbf{Spikes into the head.} The last layer, the head, produces the model's output and must receive such integers or their plain averages over time steps or positions, so every hidden layer spikes. Only the last weight layer is the head: the earlier layers of a multi-layer head are hidden layers.
\begin{carditem}
\item Passes: spike counts averaged over time, as in the seed; spikes averaged over positions, as in a global average pool; several such averages side by side, or averages over overlapping windows.
\item Fails: a ReLU or any other non-spiking activation, a membrane potential, normalization, scaling or a learned weighting placed between the last spiking neurons and the head. Such operations can act on the head's outputs instead.
\end{carditem}
\end{carditem}
\cardheading{Synaptic operations}
The evaluator counts synaptic operations per sample as NeuroBench defines them, over every Conv/Linear call and summed over time steps:\par
\begin{carditem}
\item \textbf{Effective operations.} Each product of a nonzero weight and a nonzero input counts once. Biases are not counted.
\item \textbf{ACs and MACs.} When all of a call's inputs are in \{-1, 0, 1\}, its effective operations are accumulates (ACs); otherwise they are multiply-accumulates (MACs).
\item \textbf{Dense.} Every product, zeros included.
\end{carditem}
BatchNorm, pooling and elementwise work, including neuron updates, are not counted. The per-layer table in \code{training.md} shows these counts.\par

\end{textcard}

\begin{textcard}{task\_card.md \quad objectives for CIFAR-100}{txt:task}
\cardheading{Objectives}
A run has two objectives, listed with their tolerances in \code{context.json}: \code{accuracy} and one of two forms of synaptic operations.\par
\begin{carditem}
\item \code{accuracy}: accuracy on the validation images, in percent.
\item \code{synops}: synaptic operations per sample, effective ACs and MACs alike, counted as the model contract describes.
\item \code{synops\char`\_\allowbreak{}excess}: the synaptic operations per sample above 1.2e7, \code{max(0, synops - 1.2e7)}. The seed needs about 1.13e7, so its excess is 0.
\end{carditem}
With \code{accuracy} and \code{synops}, a model's value is its accuracy times (synops / the seed's synops) ** -0.07, MnasNet's soft constraint: halving the operations raises the value by about 5\%, as much as raising the accuracy by 5\% of itself. The most valuable result is the model of highest value. With \code{accuracy} and \code{synops\char`\_\allowbreak{}excess}, operations below 1.2e7 earn nothing: the most valuable result is the most accurate model within that limit.\par

\end{textcard}

\end{document}